\documentclass[10pt,twocolumn,letterpaper]{article}
\usepackage{times,graphicx,amsmath,amssymb,booktabs}
\usepackage[numbers,sort&compress]{natbib}
\usepackage[hyphens]{url}
\usepackage{xcolor}
\usepackage[format=plain,labelformat=simple,labelsep=period,font=small,compatibility=false]{caption}
\usepackage{colortbl,enumitem,etoc,algorithm,algpseudocode}
\definecolor{cvprblue}{rgb}{0.21,0.49,0.74}
\usepackage[pagebackref,breaklinks,colorlinks,allcolors=cvprblue]{hyperref}
\usepackage[capitalize]{cleveref}
\crefname{section}{Sec.}{Secs.}
\Crefname{section}{Section}{Sections}
\crefname{table}{Tab.}{Tabs.}
\Crefname{table}{Table}{Tables}
\crefname{algorithm}{Alg.}{Algs.}
\Crefname{algorithm}{Alg.}{Algs.}
\setlist[itemize]{noitemsep,leftmargin=*,topsep=0em}

\makeatletter
\providecommand{\theHALG@line}{\thealgorithm.\arabic{ALG@line}}
\def\@maketitle{
  \newpage\null\vskip .375in
  \begin{center}
    {\Large\bfseries\@title\par}
    \vspace*{24pt}{\large\lineskip .5em
      \begin{tabular}[t]{c}\@author\space\end{tabular}\par}
    \vskip .5em\vspace*{12pt}
  \end{center}
}
\renewenvironment{abstract}
  {\centerline{\large\bfseries Abstract}\vspace*{12pt}\noindent\itshape\ignorespaces}
  {\vspace*{12pt}}
\font\elvbf=ptmb scaled 1100

\def\cvprsection{\@startsection {section}{1}{\z@}
   {-10pt plus -2pt minus -2pt}{7pt} {\large\bf}}
\def\cvprssect#1{\cvprsection*{#1}}
\def\cvprsect#1{\cvprsection{\texorpdfstring{\hskip -1em.~}{}#1}}
\def\section{\@ifstar\cvprssect\cvprsect}

\def\cvprsubsection{\@startsection {subsection}{2}{\z@}
   {-8pt plus -2pt minus -2pt}{5pt} {\elvbf}}
\def\cvprssubsect#1{\cvprsubsection*{#1}}
\def\cvprsubsect#1{\cvprsubsection{\texorpdfstring{\hskip -1em.~}{}#1}}
\def\subsection{\@ifstar\cvprssubsect\cvprsubsect}
\makeatother

\newcommand{\papertitle}{Lend Me Your Hands: \\
Exploring Egocentric-Only Pretraining of World Action Models}
\title{\papertitle}

\author{
Kaiwen Song$^{1,2}$ \quad
Tenghui Wang$^{3,2}$ \quad
Kerui Ren$^{3,1}$ \quad
Yuping He$^{1}$ \quad
Jinkai Cui$^{2}$ \quad
Haoyu Guo$^{1}$ \\
Chunhua Shen$^{4,1}$ \quad
Tao Lu$^{1}$ \quad
Junting Dong$^{1\dagger}$ \quad
Mulin Yu$^{1\dagger}$ \quad
Juyong Zhang$^{2\dagger}$ \\[4pt]
$^{1}$Shanghai Artificial Intelligence Laboratory \quad
$^{2}$University of Science and Technology of China \\
$^{3}$Shanghai Jiao Tong University \quad
$^{4}$Zhejiang University \\[4pt]
{\small $^{\dagger}$Corresponding authors}
}

\begin{document}
\etocdepthtag.toc{main}
\maketitle

\begin{abstract}
Egocentric human video is becoming an increasingly abundant source of manipulation data, yet its value for robot learning remains poorly understood.
Existing studies establish that egocentric pretraining benefits robot policies and that the benefit grows with scale, but they differ in how the data is used, which makes it difficult to determine what drives the benefit and how it compares with that of robot data.
We therefore first determine how egocentric data should be used, through a controlled study of egocentric pretraining for world action models that varies one design choice at a time under a fixed model and robot post-training protocol.
The study covers two aspects, how human actions should be represented and what role egocentric video plays, including the reference frame of actions, joint supervision, video-only pretraining, human appearance, and camera motion.
We then apply the resulting recipe at scale, pretraining on 17.5k hours of egocentric data, and compare it against pretraining on 8.3k hours of robot data with the same number of training samples on LIBERO-Plus and RoboTwin.
Without any robot data, egocentric pretraining achieves about 90\% of the improvement that robot pretraining provides over training from scratch.

{\vspace{4pt}\upshape\raggedright\noindent Project page: \url{https://kevin2000a.github.io/lend_me_your_hands/}\par}
\end{abstract}

\section{Introduction}

Learning from human manipulation offers a scalable path toward general-purpose robot policies~\cite{kareer2024egomimic,zheng2026egoscale,humanscale2026}.
Data for robot learning is often described as a pyramid~\cite{bjorck2025gr00tn1}, in which robot demonstrations form a narrow top that is costly to collect~\cite{agibotworld2025,black2024pi0,meituan2026robotics0}, and egocentric human data forms a broader middle layer~\cite{grauman2022ego4d,hoque2025egodex}.
This middle layer is growing rapidly, from about a thousand hours~\cite{hoque2025egodex,egoverse2026,openaoe} to tens of thousands~\cite{egocentric10k,ma2026openhumanwam} and to an open 100k-hour subset of a million-hour collection~\cite{nvidia2026human1m}, and recent foundation models already draw a large part of their pretraining from it~\cite{gr00t2,dyna2026dyna2,yuan2026qwenrobotmanip,miao2026internw0delta,joyai2026joyaira05,bi2026motus2,wu2026zimablue,song2026uniwam,zhao2026rynnvlalatent}.
As egocentric data becomes abundant, the central question shifts from whether it can be collected to how much it is worth for robot learning.

Previous work has established that egocentric pretraining benefits robot learning and that the benefit grows with scale~\cite{kareer2024egomimic,zheng2026egoscale,humanscale2026,dyna2026dyna2,sun2026ego4wam}, and several studies examine individual factors such as supervision type~\cite{sun2026ego4wam} or the motion of the head camera~\cite{lin2026activemimic}.
These works, however, differ in how human actions are represented, which videos are used, and how human appearance is handled, and several of them also include robot data in pretraining~\cite{kareer2024egomimic,wang2024hpt,bjorck2025gr00tn1,gr00t2}.
It therefore remains unclear how egocentric data should be used in pretraining and how its value compares with robot data.

We first determine the recipe in a controlled study.
We study egocentric-only pretraining of world action models, which jointly predict future video and actions~\cite{yuan2026fastwam,bi2025motus,openwam2026}, under a fixed model and robot post-training protocol, and evaluate out of domain on LIBERO-Plus~\cite{fei2025liberoplus} and RoboTwin~\cite{chen2025robotwin2}.
Specifically, the study covers two aspects.
For the representation of actions, expressing each action in the camera frame of its own time step maintains the alignment between actions and video and yields the largest improvement among the reference frames we compare, and supervising anatomically aligned arm joints prepares the joint action space without retargeting while preserving task-space control.
For the role of egocentric video, pretraining the video expert without action supervision does not improve over training from scratch within the pretraining lengths we study, whereas joint video and action pretraining improves steadily with longer pretraining.
Rendering human hands as robot arms provides no overall transfer gain, and conditioning the video expert on camera motion~\cite{li2025prope} compensates for the degradation caused by head motion.

We then apply the resulting recipe at scale, pretraining on 17.5k hours of egocentric data, and compare it against pretraining on 8.3k hours of real and simulated robot data with the same model and the same number of training samples.
Without any robot data, egocentric pretraining achieves about 90\% of the improvement that robot pretraining provides over training from scratch, and the difference between the two narrows as pretraining continues. The main contributions of this work are as follows.
\begin{itemize}
  \item \textbf{A controlled study of egocentric pretraining for world action models.} We examine how human actions should be represented and what role egocentric video plays under a fixed model and post-training protocol.
  \item \textbf{A comparison of egocentric and robot pretraining at scale.} We compare 17.5k hours of egocentric data with 8.3k hours of robot data at the same number of training samples, and egocentric pretraining achieves about 90\% of the improvement of robot pretraining.
  \item \textbf{A full open-source release.} We release our code, pretrained and post-trained checkpoints, and the processed egocentric corpus, including the hand annotations that we reconstruct for sources that provide video only.
\end{itemize}

\section{Related Work}

\paragraph{Pretraining of world action models.}
Video generation models pretrained on internet video carry rich priors about how scenes evolve, and a growing line of work turns them into robot policies.
Several works pretrain on video alone and add actions afterwards~\cite{wu2024gr1,cheang2024gr2,hu2024vpp,guo2026vpp2}, while world action models train video and action prediction jointly, typically with separate experts that share attention~\cite{liang2024mot,bi2025motus,yuan2026fastwam}.
Recent studies examine the architecture  of these models in a controlled way~\cite{tang2026whatmatterswam,openwam2026}.
These models are mostly pretrained on robot data from fixed cameras, whereas camera conditioning is common in video generation~\cite{miyato2024gta,li2025prope}.
We keep the architecture fixed and study how the pretraining data should be used, and we adopt camera conditioning to account for camera motion in egocentric video.

\paragraph{Human data for robot learning.}
Egocentric datasets~\cite{grauman2022ego4d,hoque2025egodex,egoverse2026,egocentric10k} have been used for co-training policies with robot data~\cite{kareer2024egomimic,wang2024hpt,bjorck2025gr00tn1,li2026aceego0,li2026egowam,liu2026wala,cai2026skelwam,song2026uniwam} and for rendering human hands as robot arms~\cite{li2025h2r,ego2robot2026,yuan2026qwenrobotmanip,jeong2026huro,miao2026internw0delta,chen2026egohumanoidv2,liu2026huge}.
Recent work pretrains on egocentric data at scale~\cite{yang2025egovla,bi2025hrdt,li2025vitra,zheng2026egoscale,humanscale2026,zhong2026egosteer,pan2026ironmind,xiang2026laptscale,gr00t2} and examines individual factors such as supervision type~\cite{sun2026ego4wam} and head-camera motion~\cite{lin2026activemimic,zhou2026activescale}.
These works differ in how human actions are represented, how human appearance is handled, and whether robot data enters pretraining, so their conclusions are hard to compare.
Concurrent with our work, Open-HumanWAM~\cite{ma2026openhumanwam} and Dyna-2~\cite{dyna2026dyna2} report scaling laws for egocentric pretraining up to 50k and one million hours.
These works study how much egocentric data is needed, whereas we study how the data should be used under egocentric-only pretraining and how it compares with robot data.

\section{Study Design}
To investigate the role of egocentric data in pretraining world action models (WAMs), we establish a common experimental setup for controlled comparisons.
We adopt a WAM baseline based on recent designs~\cite{yuan2026fastwam,bi2025motus,openwam2026,yu2026openwam,miao2026internw0delta,ye2026dreamzero,gr00t2} and hold its architecture and robot post-training protocol fixed across experiments, as described in \cref{sec:setup:wam}.
We then assemble a large egocentric corpus from public datasets and convert it into the input and supervision format required by the baseline, as detailed in \cref{sec:setup:data}.
Finally, \cref{sec:setup:efficiency} defines how we measure pretraining data efficiency for the comparisons in \cref{sec:study}.

\begin{figure*}[t]
  \centering
  \includegraphics[width=\textwidth,trim=1.5 1 2 2,clip]{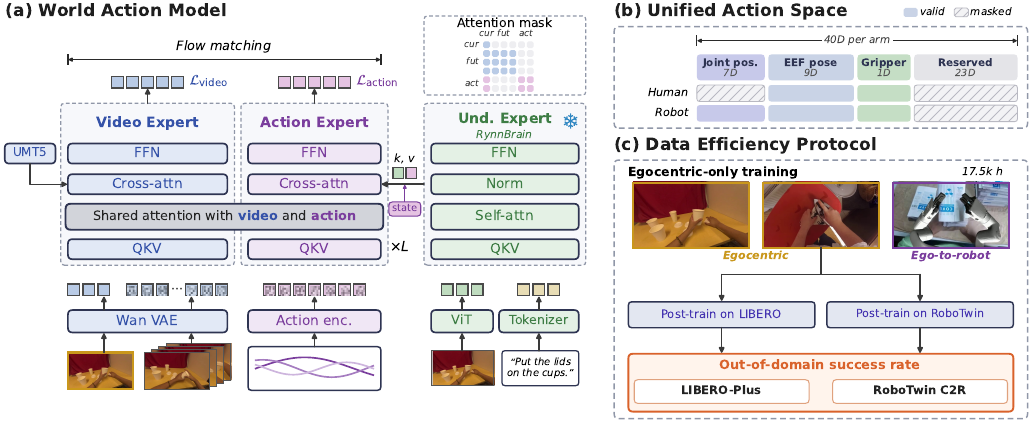}
  \caption{\textbf{Overview of the study design.}
  (a) The video and action experts share attention, and the frozen understanding expert conditions the action expert.
  (b) Human and robot data share one 80-dimensional layout for the state and the action, with missing dimensions masked.
  (c) We pretrain on egocentric data only, post-train on each benchmark with a fixed recipe, and measure out-of-domain success.}
  \label{fig:framework}
\end{figure*}

\subsection{World action model}
\label{sec:setup:wam}

\paragraph{Architecture.}
Our WAM follows the Mixture-of-Transformers design~\cite{liang2024mot} of recent world action models~\cite{bi2025motus,yuan2026fastwam,openwam2026}, in which experts with separate weights interact through joint attention, as shown in \cref{fig:framework}.
A \emph{video expert} initialized from Wan2.2-TI2V-5B~\cite{wan2025} predicts the future visual states, and an \emph{action expert} predicts the upcoming action chunk.
A frozen \emph{understanding expert}, RynnBrain~\cite{rynnbrain}, encodes the instruction and the current observation.
The action expert reads these features together with the proprioceptive state through cross-attention, while the video expert keeps the text cross-attention of Wan2.2.
Each sample is a window of 9 frames, the current observation followed by 8 future frames, paired with a chunk of 32 actions so that every future frame spans 4 action steps.
Following Fast-WAM~\cite{yuan2026fastwam}, the attention mask lets future frames attend to all video tokens, while actions attend only to the current frame and to themselves.
Video prediction thus shapes the shared representation during training, while at inference the action chunk is produced from the current frame alone without generating future video.

\paragraph{Action space.}
We use one 80-dimensional layout for the state and the action of all embodiments, so the same action expert can be pretrained on human hands and post-trained on robot arms.
Each of the two arms owns 40 dimensions, with 7 for joint angles, 9 for the end effector, 1 for the gripper opening, and 23 for other body parts that are unused in this work.
The state gives the end effector as a 9D absolute pose, a 3D position with a 6D rotation~\cite{zhou2019continuity}, and the action gives it as a 6D relative motion, a translation and an axis-angle rotation with respect to a reference frame.
For egocentric data, the choice of this frame matters because the camera moves with the head, and \cref{sec:study:action} compares the alternatives.
For a human hand, the end-effector position is the wrist position, and its orientation is given by a frame attached to the palm, which we build from the wrist and knuckle keypoints.
The gripper opening treats the hand as a parallel gripper whose jaws are the thumb tip $\mathbf{p}_\text{thumb}$ and the midpoint of the index and middle fingertips, which gives
\begin{equation}
  g = \operatorname{clip}\!\left(\frac{\big\lVert \mathbf{p}_\text{thumb} - \tfrac{1}{2}(\mathbf{p}_\text{index} + \mathbf{p}_\text{middle}) \big\rVert - d_\text{c}}{d_\text{o} - d_\text{c}},\, 0,\, 1\right),
  \label{eq:gripper}
\end{equation}
where $d_\text{c} = 5$\,cm and $d_\text{o} = 7$\,cm mark a fully closed and a fully open gripper.
Dimensions that a source does not provide are set to zero and excluded from the loss, and Sec.~B gives the full layout.

\paragraph{Training.}
Both experts are trained with flow matching~\cite{lipman2023flow}, with independent noise levels for video and actions.
The objective is
\begin{equation}
  \mathcal{L} = \lambda_\text{v}\,\mathcal{L}_\text{video} + \lambda_\text{a}\,\mathcal{L}_\text{action},
  \label{eq:loss}
\end{equation}
with $\lambda_\text{v}=0.5$ and $\lambda_\text{a}=0.1$, where $\mathcal{L}_\text{action}$ is averaged over valid action dimensions only.
Training has two stages. The model is first pretrained on egocentric data, or on robot data for the robot reference, and then post-trained on a simulation benchmark with a recipe that is identical for every pretrained variant, as described in \cref{sec:study:setup}.

\subsection{Pretraining data}
\label{sec:setup:data}

\begin{table}[t]
  \centering
  \caption{\textbf{Egocentric pretraining data.}
  Retention is the share of raw hours kept after processing.
  Ego-to-robot clips are rendered for 15 robot arms and are used only in \cref{sec:study:video}.}
  \label{tab:data}
  \small
  \setlength{\tabcolsep}{4.5pt}
  \begin{tabular}{@{}lrrr@{}}
    \toprule
    Source & Raw (h) & Processed (h) & Retention (\%) \\
    \midrule
    \multicolumn{4}{@{}l}{\emph{With 3D hand annotations}} \\
    EgoDex~\cite{hoque2025egodex}         & 821.5 & 772.2 & 94.0 \\
    EgoVerse~\cite{egoverse2026}          & 4,847.0 & 4,047.0 & 83.5 \\
    EgoStandard~\cite{egostandard}        & 8,981.8 & 7,375.7 & 82.1 \\
    Gen-HumanEgo~\cite{genhumanego}       & 1,847.6 & 1,659.0 & 89.8 \\
    OpenAoE~\cite{openaoe}                & 1,945.7 & 1,494.4 & 76.8 \\
    EgoPro~\cite{egopro}                  & 969.2 & 702.5 & 72.5 \\
    Subtotal                              & 19,412.8 & 16,050.7 & 82.7 \\
    \midrule
    \multicolumn{4}{@{}l}{\emph{Without 3D hand annotations}} \\
    Ego4D~\cite{grauman2022ego4d}         & 3,670.0 & 364.2 & 9.9 \\
    Egocentric-10K~\cite{egocentric10k}   & 10,000.0 & 1,085.4 & 10.9 \\
    Subtotal                              & 13,670.0 & 1,449.6 & 10.6 \\
    \midrule
    Total                                 & 33,082.8 & 17,500.3 & 52.9 \\
    \midrule
    \multicolumn{4}{@{}l}{\emph{Ego-to-robot video}} \\
    EgoDex                                & 821.5 & 1,701.4 & -- \\
    EgoVerse                              & 4,847.0 & 3,913.2 & -- \\
    Subtotal                              & -- & 5,614.6 & -- \\
    \bottomrule
  \end{tabular}
\end{table}

\paragraph{Datasets.}
Our egocentric corpus combines eight sources with about 17.5k hours of video after filtering, out of 33k hours raw, as listed in \cref{tab:data}.
Six of the sources come with per-frame camera and 3D hand annotations in their original release, listed in the upper part of \cref{tab:data}.
Ego4D and Egocentric-10K contain only video, and we annotate them ourselves.
EgoStandard and EgoPro additionally provide body-joint labels, which we use for the joint-supervision study in \cref{sec:study:action}.
We will release all the processed data, covering all sources together with the reconstructed hand and camera poses and the per-window filtering decisions.

\begin{figure*}[t]
  \centering
  \includegraphics[width=\textwidth,trim=2 2 2 4,clip]{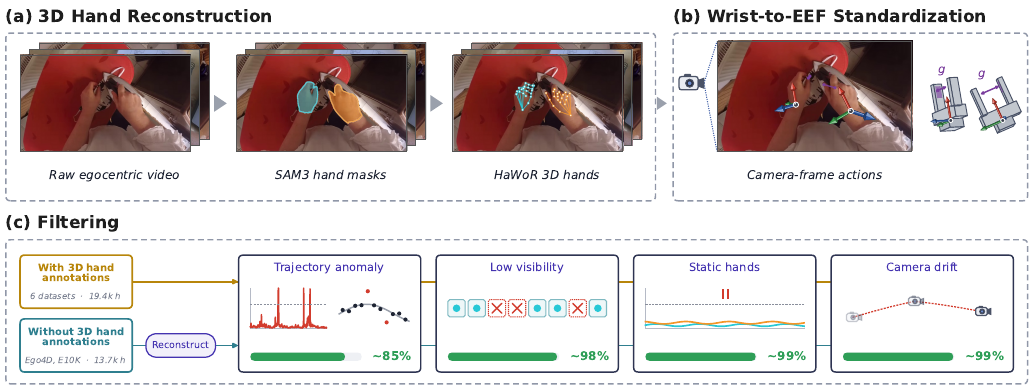}
  \caption{\textbf{Egocentric data processing.}
  (a) For sources without 3D hand annotations, we segment hands with SAM3 and reconstruct 3D hands and cameras with HaWoR.
  (b) Every hand is expressed as a wrist end effector with a virtual gripper, in the frame of the current camera.
  (c) Sources with 3D hand annotations enter the filters directly, and the others enter after reconstruction. Each rule shows the share of annotated segments that pass it.}
  \label{fig:data_pipeline}
\end{figure*}

\paragraph{Data processing.}
\Cref{fig:data_pipeline} shows the processing steps.
For Ego4D and Egocentric-10K, we first segment hands with SAM3~\cite{sam3}, reconstruct world-space MANO~\cite{romero2017mano} hands and camera trajectories with HaWoR~\cite{zhang2025hawor}, and annotate the subtasks of each clip with a vision--language model.
All sources are then converted to camera and wrist poses, and each hand is mapped to the virtual gripper of \cref{eq:gripper}. We apply the same filters to the episodes of every source.
We keep an episode only if at least one hand is tracked for more than 1\,s and over 70\% of its duration, and drop it if both hands stay static.
We remove abrupt jumps and excessive speeds in the hand and camera trajectories, and drop episodes whose camera moves more than 1\,m.
We also trim long static segments at the start and end of each episode.
Because reconstructed poses are less reliable than recorded ones, we apply the filters conservatively to the two reconstructed sources and keep only windows with consistent trajectories, which amount to 10.6\% of their raw hours, and Sec.~C.2 details the filters used for these two sources.
For the study in \cref{sec:study:video}, we also build ego-to-robot versions of EgoDex and EgoVerse ourselves, rendering the human hands as robot arms as in recent large-scale pretraining~\cite{li2025h2r,ego2robot2026,yuan2026qwenrobotmanip,jeong2026huro,miao2026internw0delta}.
Each human clip is retargeted to 15 robot arms, and every rendered clip comes with end-effector poses in the current camera frame, joint angles, and gripper openings.
We map these labels into the same 80D action space and apply the same filters.
Sec.~C of the supplementary material gives the filter definitions and thresholds, and Sec.~D describes the rendering pipeline.

\subsection{Data efficiency protocol}
\label{sec:setup:efficiency}

Previous work has shown that pretraining on egocentric data improves out-of-domain performance~\cite{openwam2026,humanscale2026,ego2robot2026,atomego2026}.
These findings raise the question of how egocentric data should be used during pretraining to improve data efficiency.
We investigate this question by comparing pretraining strategies using the same number of hours of egocentric data, with higher out-of-domain success indicating greater data efficiency.
As shown in \cref{fig:framework}(c), we pretrain each model exclusively on egocentric data, post-train all models on clean robot demonstrations using the same protocol, and evaluate them under conditions unseen during robot post-training.
These conditions are the seven perturbation dimensions of LIBERO-Plus and the randomized scenes of RoboTwin.

\section{Exploring Egocentric Pretraining}
\label{sec:study}

Egocentric human data differs from robot data in embodiment, viewpoint, and action space.
It depicts human hands, includes head-induced camera motion, and provides wrist trajectories rather than robot control commands.
Despite these differences, it captures rich hand--object interactions and their physical effects across everyday activities, with fewer task-specific collection constraints than robot demonstrations.
The resulting diversity in behaviors, objects, and scenes offers potentially transferable knowledge for robot manipulation.
We therefore study how world action models can acquire this knowledge efficiently, following the data-efficiency protocol in \cref{sec:setup:efficiency}.
Our study comprises five questions, each answered in italics.
\Cref{sec:study:setup} presents the common setup, \cref{sec:study:action} addresses Q1 and Q2 on human action representations, and \cref{sec:study:video} addresses Q3 to Q5 on what to learn from egocentric video.

\subsection{Experimental setup}
\label{sec:study:setup}
Our default pretraining setup uses the model described in \cref{sec:setup:wam}, the EgoDex and EgoVerse datasets listed in \cref{tab:data}, the loss weights $\lambda_{\text{v}}$ and $\lambda_{\text{a}}$ specified in \cref{eq:loss}, and 10k pretraining steps, unless otherwise stated.
Each study varies a single design choice while keeping the remaining settings fixed.
All models within each comparison share the same robot post-training and evaluation protocol.
On our primary benchmark, LIBERO-Plus~\cite{fei2025liberoplus}, we post-train on LIBERO demonstrations~\cite{liu2023libero} for 21,700 steps and evaluate on all 10,030 tasks across seven perturbation dimensions.
We additionally evaluate on RoboTwin 2.0~\cite{chen2025robotwin2}, post-training on clean demonstrations and evaluating in randomized scenes.
Our main baseline skips pretraining and proceeds directly to robot post-training, using the same initial weights for the video and action experts as the pretraining runs.

\subsection{Action representation}
\label{sec:study:action}

\begin{figure}[t]
  \centering
  \includegraphics[width=\linewidth]{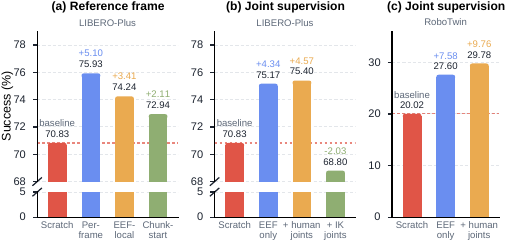}
  \caption{\textbf{Action representation.}
  Gains over training from scratch.
  (a) Reference frame and (b) joint supervision on LIBERO-Plus. (c) Joint supervision on RoboTwin.}
  \label{fig:action}
\end{figure}

\paragraph{Q1. Which reference frame of human actions benefits pretraining most?}
The choice of reference frame determines how wrist motions are represented during pretraining on egocentric data.
Robot policies commonly use the robot base, camera, or end-effector frame, with the preferred choice depending on camera placement~\cite{chi2024umi,xiaomi2026robotics1,xie2026multicam}.
While these studies focus on fixed or wrist-mounted cameras, the choice of reference frame for head-mounted cameras remains underexplored~\cite{kareer2024egomimic,hoque2025egodex,zheng2026egoscale,lin2026activemimic,li2026egowam,pan2026ironmind,song2026uniwam}.
We therefore compare three reference frames to assess how they affect the data efficiency of pretraining on egocentric data.

Let $(\mathbf{p}_k^{F}, \mathbf{R}_k^{F})$ denote the wrist position and rotation at action step $k$ expressed in frame $F$, where $k=0$ is the current observation and $C_k$ is the camera at step $k$.
The three frames define the translation and rotation of the $k$-th action of a chunk as
\begin{equation}
  \begin{alignedat}{3}
    &\text{Per-frame:}   \quad && \mathbf{p}_k^{C_k} - \mathbf{p}_0^{C_0},         \quad && \operatorname{Log}(\mathbf{R}_k^{C_k} (\mathbf{R}_0^{C_0})^{\top}), \\
    &\text{Chunk-start:} \quad && \mathbf{p}_k^{C_0} - \mathbf{p}_0^{C_0},         \quad && \operatorname{Log}(\mathbf{R}_k^{C_0} (\mathbf{R}_0^{C_0})^{\top}), \\
    &\text{EEF-local:}   \quad && (\mathbf{R}_0^{F})^{\top} (\mathbf{p}_k^{F} - \mathbf{p}_0^{F}), \quad && \operatorname{Log}((\mathbf{R}_0^{F})^{\top} \mathbf{R}_k^{F}),
  \end{alignedat}
\end{equation}
where $F$ is any fixed frame, on which the EEF-local action does not depend.
The per-frame camera frame expresses each step in the camera of its own time step, the chunk-start camera frame expresses all steps in the camera of the current observation, and the EEF-local frame expresses them relative to the current wrist pose.

All three reference frames outperform the baseline without pretraining on egocentric data, with gains of 5.10 percentage points for per-frame camera coordinates, 3.41 for EEF-local coordinates, and 2.11 for chunk-start coordinates (\cref{fig:action}(a)).
These results suggest that aligning actions with their corresponding visual observations improves transfer.
EEF-local coordinates naturally suit wrist-mounted cameras, but relating them to head-mounted views requires inferring the changing wrist-to-camera transform.
Chunk-start coordinates $C_0$ align with the initial view, but subsequent head motion creates a mismatch with the camera frames $C_k$ of future observations.
Per-frame camera coordinates measure how the wrist moves in the view of the camera itself, which includes the apparent motion caused by the head but keeps the $k$-th action aligned with the position of the hand in the $k$-th future frame.
These coordinates also reduce to the fixed camera coordinates used during robot post-training.
\emph{Expressing each action in its corresponding camera frame maintains action--video alignment and yields the highest data efficiency among the three choices.}

\paragraph{Q2. Can human arm motions supervise joint actions without retargeting?}
Wrist-pose supervision targets task-space control but leaves the joint outputs untrained.
Adding human arm joint supervision could prepare these outputs for joint-space control, yet differences between human and robot arms may affect transfer.
We therefore study whether this supervision supports joint-space control while preserving performance on tasks controlled in end-effector space.
Prior work obtains robot joint labels through inverse-kinematics retargeting~\cite{ego2robot2026,yuan2026qwenrobotmanip}, introducing morphology-specific labels and additional preprocessing.
Instead, we derive joint supervision directly from human arm motions using an anatomical model.

EgoPro and EgoStandard provide per-frame human body parameters with three-DoF joint rotations, as in SMPL~\cite{loper2015smpl}, many of which lack direct counterparts in robot arms with revolute joints.
We fit these bodies to the biomechanical SKEL model~\cite{keller2023skel}, which constrains joint motion to anatomical axes, as described in Sec.~D.1.
SKEL represents each arm with seven degrees of freedom, three at the shoulder, one at the elbow, one for forearm rotation, and two at the wrist.
We use these seven angles to supervise the joint slots in the 80-dimensional action space defined in \cref{sec:setup:wam}, alongside wrist-pose supervision under the same action loss.
The EEF-only variant uses the same pretraining data with end-effector supervision only.

Although human and robot arms differ in link lengths and joint offsets, joint supervision encourages the model to learn whole-arm motion and trains the joint outputs that remain masked under end-effector supervision alone.
This provides an initialization for adapting these outputs to the robot during post-training.
On LIBERO-Plus, which uses end-effector control, adding joint supervision yields a success rate of 75.40\%, comparable to 75.17\% with end-effector supervision alone and above the 70.83\% baseline without pretraining (\cref{fig:action}(b)).
In contrast, Franka joint labels from a simple inverse-kinematics solver lower success to 68.80\%, below the baseline, which we attribute to labels that describe a robot arm absent from the video.
On RoboTwin, which uses joint-space control for both arms, pretraining with end-effector supervision alone achieves 27.60\% success, and adding SKEL joint supervision further raises it to 29.78\%, compared with 20.02\% for the baseline without pretraining (\cref{fig:action}(c)).
\emph{Supervising anatomically aligned human arm joints therefore prepares joint actions without retargeting and keeps task-space control.}

\subsection{Role of egocentric video}
\label{sec:study:video}

\begin{figure}[t]
  \centering
  \includegraphics[width=\linewidth]{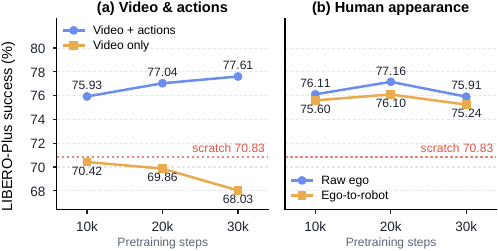}
  \caption{\textbf{Role of egocentric video on LIBERO-Plus.}
  Success over pretraining steps, with training from scratch as the red dashed line.
  (a) Pretraining on video and actions and on video only, both with a learning rate of $5\times10^{-5}$.
  (b) Raw egocentric video and its ego-to-robot version of the same clips.}
  \label{fig:video}
\end{figure}

\paragraph{Q3. Is egocentric video alone sufficient to obtain most of the pretraining benefit?}
A world action model can learn from egocentric data through two signals, the video it predicts and the actions it predicts.
Earlier work finds that pretraining on video alone, without actions, helps the policy that is trained afterwards~\cite{wu2024gr1,cheang2024gr2,hu2024vpp,wu2026zimablue,guo2026vpp2,sun2026ego4wam}.
We therefore ask whether pretraining on egocentric video alone already recovers most of the gain of egocentric pretraining. To separate the two signals, we pretrain the video expert alone on the same videos, without any action supervision, and compare it with joint pretraining under the same learning rate and number of steps.

\Cref{fig:video}(a) compares the two settings.
Joint pretraining with video and actions improves with longer pretraining, reaching 75.93, 77.04, and 77.61 after 10k, 20k, and 30k steps.
Video-only pretraining stays below training from scratch at every length, with 70.42, 69.86, and 68.03.
We see three reasons for this gap.
First, egocentric frames change mostly because the head moves and the scene changes, so pixel prediction alone puts little pressure on modeling hand motion and object responses.
Second, joint pretraining also trains the action expert and its attention to the video expert, which video-only pretraining leaves at their initialization.
Third, our video expert starts from a strong video generator, and further training on egocentric video alone pulls its features toward human hand appearance and a single egocentric view, away from the robot scenes of post-training.
\emph{Pretraining the video expert on video prediction alone is therefore not sufficient, and egocentric pretraining needs supervision of the action expert.}

\paragraph{Q4. Is rendering human hands as robot arms necessary for world action models?}
Egocentric video depicts human hands, whereas robot observations contain grippers.
A common approach to reducing this embodiment gap replaces human hands with rendered robot arms, producing what we call ego-to-robot video~\cite{li2025h2r,ego2robot2026,yuan2026qwenrobotmanip,jeong2026huro,miao2026internw0delta,chen2026egohumanoidv2,liu2026huge}.
Although this approach has benefited VLA training, its value for world action models is less clear, since predicting future frames may make these models sensitive to rendering-induced temporal artifacts, particularly those arising from depth-based compositing.
We therefore examine whether ego-to-robot video improves pretraining for world action models.
Ego-to-robot conversion includes additional filtering associated with inverse kinematics, described in Sec.~D.2, potentially favoring motions compatible with the target robot.
Comparing the converted videos with unfiltered egocentric data would therefore confound the effects of rendering and data selection.
We control for data selection by using exactly the same clips in both conditions, varying only whether the videos are original or rendered and retaining end-effector supervision in both.

As shown in \cref{fig:video}(b), ego-to-robot video achieves 75.60\% success after 10k steps, trailing the matched raw egocentric video by 0.51 percentage points, and remains behind at 20k and 30k steps.
Although overall performance is similar, rendering reduces success by 11.1 points under camera changes and 4.9 points under sensor noise, while improving it by 6.8 points under robot initial-state perturbations.
One possible explanation is that rendering the arm from the recorded head pose and compositing it using depth introduces viewpoint-dependent artifacts.
The model may rely on these artifacts to locate the arm, making it less robust to camera changes and image noise.
Conversely, exposure to rendered robot arms in diverse poses may explain the improvement under robot initial-state perturbations.
\emph{In our setting, ego-to-robot rendering provides no overall transfer gain and reduces robustness to camera changes.}

\begin{figure}[t]
  \centering
  \includegraphics[width=\linewidth,trim=1 1.5 1 3,clip]{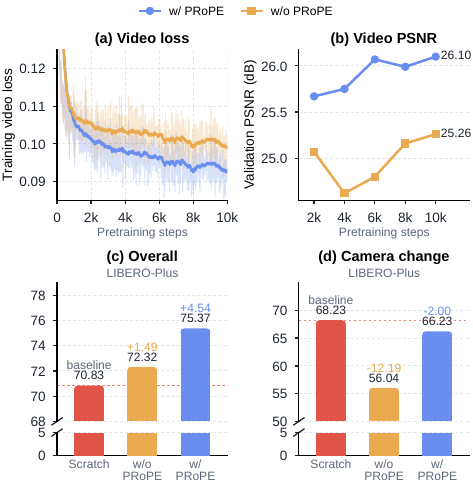}
  \caption{\textbf{Camera conditioning study.}
  (a) Training video loss, raw in light color and smoothed in dark.
  (b) Validation PSNR of the predicted video.
  (c) Success overall and (d) under camera changes, with the gain over training from scratch above each bar.}
  \label{fig:prope}
\end{figure}

\paragraph{Q5. How does camera motion affect egocentric pretraining, and can camera conditioning compensate for it?}
In egocentric video, the head moves while the hands act, so the change between two frames mixes the motion of the camera with the motion of the scene.
Video generation models condition on the camera to control the viewpoint, either with Pl\"ucker ray embeddings added to the input or with geometric transforms inside attention~\cite{miyato2024gta,li2025prope}.
Our goal is different.
We do not want to control the camera but to remove its effect, so that the model no longer has to explain head motion and can focus on how the hands and objects move.
World action models are mostly trained on robot data from fixed cameras and do not face this problem~\cite{yuan2026fastwam,bi2025motus}.
This raises two questions, whether larger camera motion hurts egocentric pretraining, and whether telling the model how the camera moves can compensate for it.
Notably, we use a variant of PRoPE that needs no camera parameters for robot data, so post-training and mixed training with fixed-camera robot data require no calibration.

PRoPE~\cite{li2025prope} adds no parameters.
For latent frame $f$ of an egocentric clip, let $\mathbf{T}_f$ map the current camera $C_0$ to camera $C_f$, and let $\bar{\mathbf{K}}$ be the intrinsics normalized to image coordinates in $[-1,1]$.
Every video token $i$ of frame $f$ carries the projection $\mathbf{P}_i = \operatorname{lift}(\bar{\mathbf{K}})\,\mathbf{T}_f \in \mathbb{R}^{4\times4}$, and with $\hat{\mathbf{P}}_i = \mathbf{I}_{d/4}\otimes\mathbf{P}_i$ on each attention head, the attention between video tokens after RoPE becomes
\begin{equation}
  \label{eq:prope}
  \mathbf{o}_i = \hat{\mathbf{P}}_i \sum_j \operatorname{softmax}_j\Big(\tfrac{1}{\sqrt{d}}\,\mathbf{q}_i^\top \hat{\mathbf{P}}_i \hat{\mathbf{P}}_j^{-1} \mathbf{k}_j\Big)\, \hat{\mathbf{P}}_j^{-1} \mathbf{v}_j ,
\end{equation}
so each attention logit depends on the cameras only through the relative transform $\hat{\mathbf{P}}_i \hat{\mathbf{P}}_j^{-1}$.
We apply it only to egocentric clips whose cameras are calibrated and move.
For robot clips, including all post-training data, $\hat{\mathbf{P}}_i = \mathbf{I}$ and \cref{eq:prope} reduces to the original attention, so no camera parameters are needed.
We compare pretraining with and without PRoPE on all sources in \cref{tab:data}, and the two runs differ only in PRoPE.
These sources include recordings made while walking and turning and thus contain large camera motion, with an 80th percentile of 6.7\,cm in translation and 6.5$^\circ$ in rotation between the current and the predicted frames.

Without PRoPE, egocentric pretraining reaches 72.32\% success, and its performance under camera changes falls to 56.04\%, 12.2 percentage points below the baseline without pretraining.
With PRoPE, success rises to 75.37\% and performance under camera changes recovers to 66.23\%, which restores 10.2 of the 12.2 points (\cref{fig:prope}(c,d)).
PRoPE also improves video prediction.
At 10k steps, the smoothed training video loss is 0.0928 with PRoPE versus 0.0992 without and validation PSNR increases from 25.26 to 26.10\,dB (\cref{fig:prope}(a,b)).
These results suggest that geometric camera conditioning helps distinguish head-induced image motion from scene dynamics, reducing the entanglement of viewpoint and scene representations.
Since PRoPE is inactive during post-training, these gains arise from its use during pretraining.
\emph{Large camera motion therefore hurts egocentric pretraining, and conditioning on the camera compensates for most of this effect.}

\section{Scaling Egocentric Pretraining}

With the conclusions of \cref{sec:study}, we now ask how close egocentric pretraining comes to pretraining on robot data, and how this gap changes as the amount of  data grows.

\begin{table}[t]
  \centering
  \caption{\textbf{Pretraining data of the scaling study.} Every training window is counted once. Image tokens count only unmasked ones, which is 144 per egocentric sample and 288 per robot sample.}
  \label{tab:scaling_data}
  \small
  \setlength{\tabcolsep}{5pt}
  \begin{tabular}{@{}lccccc@{}}
    \toprule
    & & & \multicolumn{3}{c}{Tokens} \\
    \cmidrule(l){4-6}
    Pretraining & Hours & Samples & Image & Action & Total \\
    \midrule
    Egocentric & 17.5k & 1.40B & 202B & 44.9B & 247B \\
    Robot      & 8.3k  & 770M  & 222B & 24.6B & 246B \\
    \bottomrule
  \end{tabular}
\end{table}

\subsection{Protocol}
We pretrain two models with the same architecture, window, batch size, and initialization.
The egocentric run follows the recipe of \cref{sec:study} and uses all 17.5k hours in~\cref{tab:data}.
Human actions are expressed in the camera frame of their own time step, and arm joints are supervised for the sources that provide them.
The attention of the video expert is conditioned on camera motion through PRoPE.
The robot run uses 8.3k hours of public robot data from InternData-A1~\cite{tian2025interndataa1}, AgiBotWorld~\cite{agibotworld2025}, ABC-130K~\cite{allshire2026abc}, RoboCOIN~\cite{wu2025robocoin}, and Galaxea~\cite{jiang2025galaxea}.
Notably, InternData-A1 is simulated data, so the robot corpus is closer to the simulated benchmarks on which we evaluate.
Both runs train on 64 A800 GPUs with a global batch of 1,024 samples for 90k steps, and we post-train the checkpoints at 10k, 30k, 50k, 70k, and 90k steps with the protocol of \cref{sec:study:setup}.
Both runs use a peak learning rate of $5\times10^{-5}$ with a linear warm-up over the first 5,000 steps followed by cosine decay over a horizon of 100k steps to $1\times10^{-5}$, so the models we evaluate at 90k steps are taken before the end of the schedule, and they differ in the weight of the action loss, 0.1 for the egocentric run and 1.0 for the robot run.
On LIBERO-Plus, post-training of the egocentric run masks the main camera with a probability of 15\% per sample, because egocentric pretraining sees only the head camera and the model otherwise relies too strongly on this view, as analyzed in Sec.~F.2.
On RoboTwin, we post-train with end-effector and joint actions together in the clean-to-randomized setting and execute the end-effector actions during evaluation.
\Cref{tab:scaling_data} compares the two pretraining corpora.
Most egocentric datasets provide no wrist camera, so the egocentric corpus contains fewer image tokens per sample than the robot corpus, and the two corpora contain a similar number of tokens in total.

\begin{table}[t]
  \centering
  \caption{\textbf{Final results of the scaling study and comparison with published methods.} Success rate in percent. C2C and C2R denote the clean-to-clean and clean-to-randomized settings of RoboTwin. The best result in each column is in bold.}
  \label{tab:scaling_final}
  \footnotesize
  \setlength{\tabcolsep}{2.5pt}
  \resizebox{\linewidth}{!}{\begin{tabular}{@{}llccc@{}}
    \toprule
    & & \multicolumn{2}{c}{RoboTwin} & LIBERO-Plus \\
    \cmidrule(lr){3-4} \cmidrule(l){5-5}
    Method & Pretraining & C2C & C2R & Total \\
    \midrule
    \multicolumn{5}{@{}l}{\emph{Vision-language-action models}} \\
    $\pi_{0.5}$~\cite{black2025pi05} & Robot & 73.1 & 47.9 & 84.4 \\
    X-VLA~\cite{zheng2025xvla} & Robot & 68.0 & 20.9 & -- \\
    Spatial Forcing~\cite{li2025spatialforcing} & Robot & 77.2 & 26.7 & -- \\
    Qwen-RobotManip-Context~\cite{yuan2026qwenrobotmanip} & Mixed & 84.7 & 69.4 & 91.4 \\
    \midrule
    \multicolumn{5}{@{}l}{\emph{World action models}} \\
    Fast-WAM~\cite{yuan2026fastwam} & None & 77.8 & 1.9 & 51.5 \\
    4D-WAM~\cite{yang20264dwam} & Robot & 81.5 & 41.8 & 71.0 \\
    OpenWAM-$\alpha$~\cite{openwam2026} & Mixed & 89.4 & 48.7 & 69.2 \\
    InternW0-$\Delta$~\cite{miao2026internw0delta} & Mixed & \textbf{90.0} & \textbf{71.9} & \textbf{92.8} \\
    \midrule
    Ours & Human & 79.6 & 47.9 & 81.0 \\
    \bottomrule
  \end{tabular}}
\end{table}
\vspace{-0.0em}
\subsection{Egocentric versus robot pretraining}
\begin{figure}[t]
  \centering
  \includegraphics[width=\linewidth]{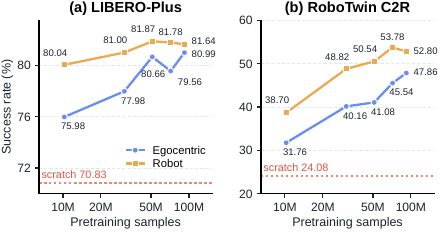}
  \caption{\textbf{Data efficiency of egocentric and robot pretraining.}
  Success rate after the same post-training, as a function of the number of pretraining samples on a logarithmic axis.
  Dashed lines mark training from scratch.
  (a) LIBERO-Plus. (b) RoboTwin in the clean-to-randomized (C2R) setting.}
  \label{fig:scaling}
\end{figure}

\Cref{fig:scaling} compares the two runs on LIBERO-Plus and on RoboTwin~\cite{chen2025robotwin2} in the clean-to-randomized setting, post-training on clean scenes and evaluating on randomized scenes.
\emph{Without any robot data, egocentric pretraining achieves about 90\% of the improvement that robot pretraining provides over training from scratch.}

On LIBERO-Plus, training from scratch reaches 70.83\%.
After 90k steps, egocentric pretraining reaches 80.99\% and robot pretraining reaches 81.64\%, so egocentric pretraining achieves 94\% of the improvement of robot pretraining.
On RoboTwin in the clean-to-randomized setting, training from scratch reaches 24.08\%.
After 90k steps, egocentric pretraining reaches 47.86\% and robot pretraining reaches 52.80\%, which corresponds to 83\% of the improvement of robot pretraining.
The difference between the two runs narrows with longer pretraining, from 4.1 to 0.7 points between 10k and 90k steps on LIBERO-Plus and from 8.2 to 4.9 points between 70k and 90k steps on RoboTwin.

\subsection{Final results}
\Cref{tab:scaling_final} compares the egocentric run with published results on RoboTwin and LIBERO-Plus.
The results of the other methods are taken from InternW0-$\Delta$~\cite{miao2026internw0delta}, and the table marks the embodied data on which each method is pretrained.
Without any robot data in pretraining, our model reaches 79.6\% and 47.9\% on the two RoboTwin settings and 81.0\% on LIBERO-Plus.
In the clean-to-randomized setting, it matches $\pi_{0.5}$ and exceeds 4D-WAM, X-VLA, and Spatial Forcing, all of which are pretrained on robot data, and it is within one point of OpenWAM-$\alpha$, which is pretrained on both robot and human data.
On LIBERO-Plus, it exceeds 4D-WAM and OpenWAM-$\alpha$ by 10.0 and 11.8 points and remains 3.4 points below $\pi_{0.5}$.
In the clean-to-clean setting, training and evaluation scenes follow the same distribution and the methods differ less, with our model above the three vision-language-action models pretrained on robot data and below the pretrained world action models.
Relative to Fast-WAM, which uses no embodied pretraining, our model is 1.8 points higher in this setting and 46.0 points higher in the clean-to-randomized setting, which indicates that the benefit of egocentric pretraining lies mainly in out-of-domain generalization.
Sec.~A of the supplementary material reports real-robot experiments.

\section{Conclusion}
In this paper, we study how egocentric human data should be used to pretrain world action models and how its value compares with that of robot data.
Our controlled study shows that the value of egocentric data comes from action supervision that stays aligned with the video.
Expressing actions in the camera frame of their own time step, supervising human arm joints, and conditioning the video expert on camera motion each improve transfer, whereas pretraining the video expert on video prediction alone and rendering human hands as robot arms do not.
With the resulting recipe and without any robot data, pretraining on 17.5k hours of egocentric data achieves about 90\% of the improvement that robot pretraining provides at the same number of training samples, and the gap narrows with longer pretraining.

Every day, people perform countless manipulation tasks with their own hands, each a demonstration that a robot could learn from.
We believe that letting people lend their hands to robots offers a promising, scalable, and diverse source of data for general-purpose robot policies.
\vspace{-1em}
\paragraph{Limitations and future work.}
We map each human hand to a parallel gripper, which discards finger motion, and extending the recipe to dexterous hands is left for future work. Most egocentric datasets provide only a head camera, whereas robots mostly rely on wrist cameras for fine manipulation, and collecting more human data with wrist-mounted cameras may reduce this mismatch.

\makeatletter\@secpenalty=0\relax\makeatother
\clearpage
\twocolumn[
  \centering\Large
  \textbf{\papertitle}\\
  \vspace{0.5em}Supplementary Material \\
  \vspace{1em}
]
\appendix
\etocdepthtag.toc{suppl}
\etocsettagdepth{main}{none}
\etocsettagdepth{suppl}{subsection}
\etocsettocstyle{\noindent\textbf{\large Contents}\par\vspace{2pt}}{\vspace{6pt}}
\tableofcontents

\section{Real-robot experiments}
This section examines whether a model pretrained on egocentric data alone can be deployed on a physical robot after post-training.
The evaluation is qualitative.
Real-robot trials are few and sensitive to the initial placement of objects and to the state of the hardware, so success rates at this scale do not support reliable comparisons, and this work therefore relies mainly on the results on the two simulated benchmarks in the main text.
\paragraph{Platform.}
The experiments use an ACONe bimanual robot.
Each arm has six joints and a gripper, and the policy outputs 14-dimensional absolute joint actions, ordered as the six joints and the gripper of the left arm followed by those of the right arm.
The state has the same 14 dimensions.
Data are recorded and the robot is controlled at 30\,Hz, so an action chunk of 32 steps covers about 1.07\,s.
The robot has three RGB cameras, a head camera with an egocentric view and one camera on each wrist.
Each view is resized from $640\times480$ to $256\times192$, and the views are stacked vertically on one canvas.

\paragraph{Tasks and post-training.}
\Cref{tab:suppl:real_tasks} lists the two tasks.
For each task, 5\% of the demonstrations are held out for validation, and the model is post-trained for 10 epochs on the rest.
All runs start from the model pretrained on egocentric data for 90k steps.
They use a global batch size of 128, a learning rate of $5\times10^{-5}$ with cosine decay, and bfloat16 precision.
Training uses real-time chunking with a maximum delay of 16 steps.
Actions and states are normalized with the 1st and 99th percentiles computed over all demonstrations of the task.

\begin{table*}[t]
  \centering
  \caption{\textbf{Real-robot tasks.} Demonstrations, frames, post-training epochs, and post-training steps of each task.}
  \label{tab:suppl:real_tasks}
  \small
  \setlength{\tabcolsep}{6pt}
  \begin{tabular*}{\linewidth}{@{\extracolsep{\fill}}llrrrr@{}}
    \toprule
    Task & Instruction & Demos & Frames & Epochs & Steps \\
    \midrule
    Fill a cup & pour water into cup & 137 & 244,440 & 10 & 18,140 \\
    Put bread in the toaster & place bread into toaster & 304 & 311,631 & 10 & 23,030 \\
    \bottomrule
  \end{tabular*}
\end{table*}
\begin{figure*}[t]
  \centering
  \includegraphics[width=\textwidth]{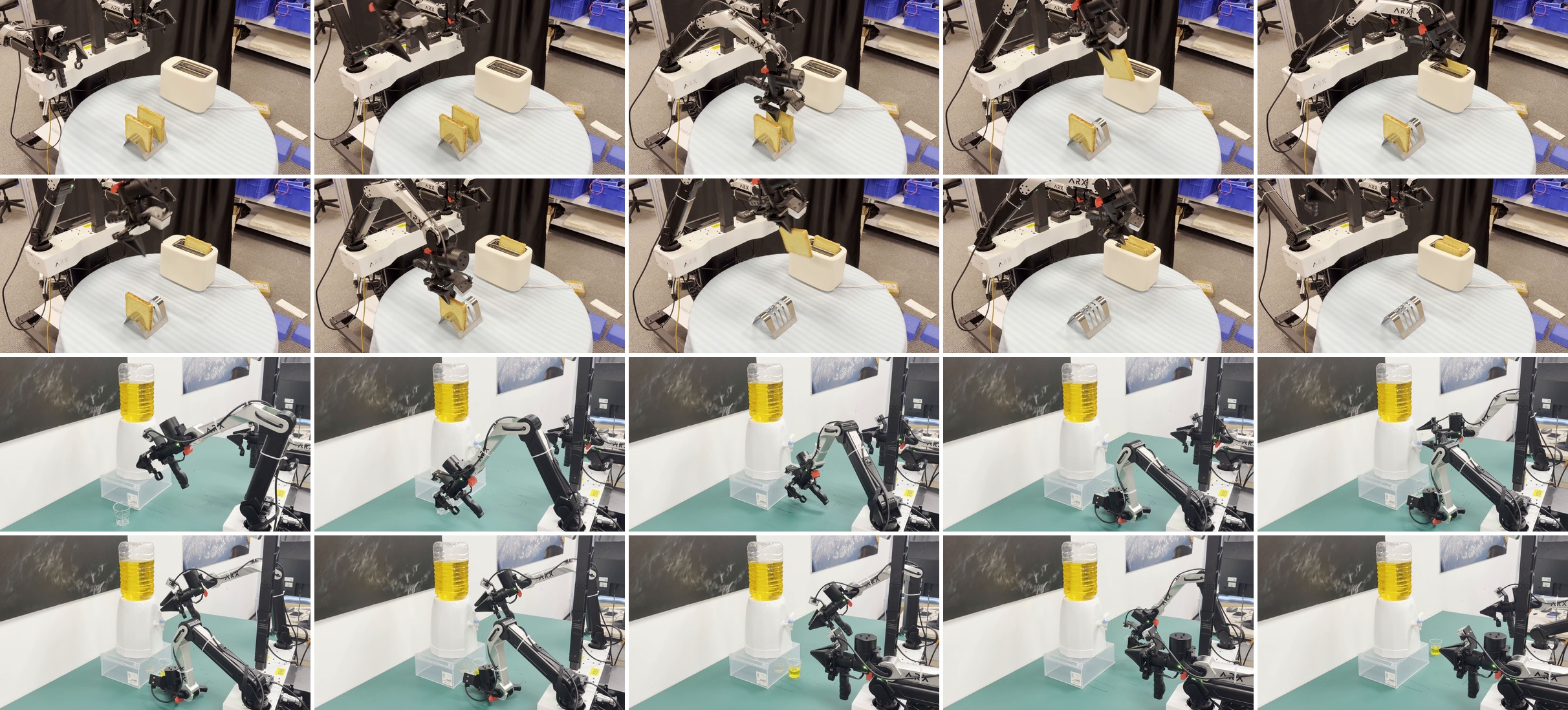}
  \caption{\textbf{Real-robot rollouts.} Frames from one rollout of Put bread in the toaster (top two rows) and of Fill a cup (bottom two rows), ordered in time from left to right and from top to bottom. The supplementary video shows both rollouts in full.}
  \label{fig:suppl_real}
\end{figure*}
\paragraph{Results.}
\Cref{fig:suppl_real} shows frames from rollouts of both tasks, and the supplementary video contains the full rollouts.
In Put bread in the toaster, the robot picks the two slices of bread from the rack one after the other and inserts each into a slot of the toaster.
In Fill a cup, the robot moves the cup under the tap of a water dispenser, operates the tap until the cup is filled, and places the filled cup back on the table.
Both tasks require contact with small objects and several steps in sequence, and the rollouts shown complete all of them.

\section{Implementation details}
The video expert is the Wan2.2-TI2V-5B diffusion transformer with 30 layers and hidden size 3072.
The action expert is a 30-layer diffusion transformer with hidden size 1024, initialized by linearly interpolating the weights of the video expert as in Fast-WAM~\cite{yuan2026fastwam}.
The understanding expert is RynnBrain-1.1 with 2B parameters and stays frozen.
Each training window covers 33 time steps, which are the current observation and the 32 future action steps, and 9 video frames are taken from it at one frame every four steps, at a resolution of 384 by 256.
Both experts use flow matching with a timestep shift of 5 and 1,000 training timesteps.

\paragraph{State and action layout.}
The proprioceptive state and the action share the 80-dimensional layout of Sec.~3.1, which follows InternW0-$\Delta$~\cite{miao2026internw0delta}, and \cref{tab:suppl_layout} lists the 40 dimensions of one arm.
The state holds the values at the current observation.
For egocentric data, its end-effector entries are the wrist position and the 6D palm rotation in the current camera frame, $(\mathbf{p}_0^{C_0}, \mathbf{R}_0^{C_0})$ in the notation of Sec.~4.2, so the state is not constant even though the actions are relative.
Dimensions that a source does not provide are set to zero in the state, and the model receives no mask that marks them.
On the output side these dimensions are excluded from the loss, and the end-effector action is a 6D relative motion made of a translation and an axis-angle rotation.

\begin{table}[t]
  \centering
  \caption{\textbf{Layout of the state and action vectors for one arm.} The two arms are concatenated into 80 dimensions.}
  \label{tab:suppl_layout}
  \footnotesize
  \setlength{\tabcolsep}{3pt}
  \begin{tabular*}{\linewidth}{@{\extracolsep{\fill}}lcl@{}}
    \toprule
    Component & Dims & State for egocentric data \\
    \midrule
    Joint angles & 7 & Arm joints if provided, else zero \\
    End-effector position & 3 & Wrist position, camera frame \\
    End-effector rotation & 6 & Palm rotation, camera frame \\
    Gripper opening & 1 & Opening of Eq.~(1) \\
    Reserved & 23 & Zero \\
    \midrule
    Total per arm & 40 & \\
    \bottomrule
  \end{tabular*}
\end{table}

\paragraph{Post-training settings.}
\Cref{tab:suppl_posttrain} lists the post-training settings of the two benchmarks.
Every pretrained checkpoint and the baseline trained from scratch use the same settings on a benchmark.
\paragraph{Pretraining settings of the studies.}
The pretraining runs of Sec.~4 share the same settings and differ only in the data, the action supervision, and the number of GPUs.
All runs use NVIDIA A800 GPUs with 80\,GB of memory and a global batch size of 1,024, which is 32 per GPU on 32 GPUs, or 16 per GPU on 64 GPUs for the two runs of Q5.
The video expert is initialized from Wan2.2-TI2V-5B and the action expert from the interpolated ActionDiT of FastWAM, and the vision--language model RynnBrain1.1-2B is kept frozen.
We use AdamW with $\beta_1=0.9$ and $\beta_2=0.95$, a peak learning rate of $5\times10^{-5}$ with a linear warm-up over the first 5,000 steps and cosine decay over a horizon of 100k steps to $1\times10^{-5}$, a weight decay of 0.01, gradient clipping at 1.0, and bfloat16 precision.
The horizon is the same for every pretraining run, so a checkpoint taken at 10k, 30k, 50k, 70k, or 90k steps always sees the same learning rate at the same step, and the runs we stop early are stopped before the end of the schedule.
The loss weights are 0.5 for video and 0.1 for actions, and joint angles are supervised within the action loss together with the end-effector terms.
No exponential moving average of the weights is used.
Checkpoints at 10k, 20k, and 30k steps of one setting come from a single training run or from a run resumed with its full training state.
\Cref{tab:suppl:compute} lists the cost of each run.

\begin{table}[t]
  \centering
  \caption{\textbf{Pretraining cost of the studies of Sec.~4.} Wall-clock hours and GPU hours are approximate and are given at 10k, 20k, and 30k steps where a run has several checkpoints. The runs of Q1, Q2, and Q5 have 10k steps.}
  \label{tab:suppl:compute}
  \footnotesize
  \setlength{\tabcolsep}{3pt}
  \begin{tabular*}{\linewidth}{@{\extracolsep{\fill}}lccc@{}}
    \toprule
    Run & GPUs & Hours & GPU hours \\
    \midrule
    Q1, each run & 32 & 15 & 480 \\
    Q2, each run & 32 & 14 & 440 \\
    Q3, video and actions & 32 & 15 / 30 / 45 & 490 / 970 / 1,450 \\
    Q3, video only & 32 & 11 / 22 / 32 & 340 / 690 / 1,030 \\
    Q3, video only, $10^{-5}$ & 32 & 11 / 21 / 32 & 340 / 690 / 1,030 \\
    Q4, raw egocentric & 32 & 14 / 27 / 41 & 440 / 870 / 1,310 \\
    Q4, ego-to-robot & 32 & 14 / 27 / 41 & 440 / 870 / 1,310 \\
    Q5, each run & 64 & 8 & 490 \\
    \bottomrule
  \end{tabular*}
\end{table}
On RoboTwin 2.0, each of the 50 tasks is evaluated for 100 episodes with unseen instructions in the clean and in the randomized setting, which gives 5,000 episodes per setting.

\begin{table*}[t]
  \centering
  \caption{\textbf{Post-training settings.} The model, the window, and the flow-matching schedule are the same as in pretraining.}
  \label{tab:suppl_posttrain}
  \small
  \setlength{\tabcolsep}{6pt}
  \begin{tabular*}{\linewidth}{@{\extracolsep{\fill}}lll@{}}
    \toprule
    Setting & LIBERO-Plus & RoboTwin 2.0 \\
    \midrule
    Training data & 1,712 LIBERO demonstrations & 50 tasks, 50 clean demonstrations each \\
    Cameras & Main and wrist & Head and two wrist \\
    Video resolution & $384\times256$, two views stacked & $384\times256$, three views \\
    Frames and action horizon & 9 and 32 & 9 and 32 \\
    Control space & End effector & Joint (Sec.~4.2), end effector and joint (Sec.~5) \\
    Action normalization & Min--max for each action step & Z-score \\
    Data augmentation & None & Color jitter with probability 0.8 \\
    Masking of the main camera & 15\%, egocentric run of Sec.~5 & None \\
    \midrule
    GPUs and batch size per GPU & 16 and 8 & 16 and 16 \\
    Global batch size & 128 & 256 \\
    Training steps & 21,700 & 21,450 \\
    Optimizer & AdamW & AdamW \\
    Learning rate & $1\times10^{-4}$ & $5\times10^{-5}$ \\
    Learning-rate schedule & 5\% warm-up, then cosine decay & 5\% warm-up, then cosine decay \\
    Weight decay & $1\times10^{-2}$ & $1\times10^{-2}$ \\
    Gradient clipping & 1.0 & 1.0 \\
    Mixed precision & bfloat16 & bfloat16 \\
    Video and action loss weights & 1.0 and 1.0 & 1.0 and 1.0 \\
    \midrule
    Denoising steps at inference & 10 & 10 \\
    Actions executed per chunk & 10 of 32 & 24 of 32 \\
    Evaluation & 10,030 tasks, one episode each & 50 tasks, 100 episodes each per setting \\
    \bottomrule
  \end{tabular*}
\end{table*}
\paragraph{Camera conditioning.}
We give the details of the camera conditioning of Sec.~4.3.
Let $\mathbf{K}$ be the $3\times3$ intrinsics scaled to the region of the canvas that holds the egocentric view, and let $W$ and $H$ be the width and height of this region in pixels.
The normalized intrinsics are $\bar{\mathbf{K}} = \mathbf{N}\mathbf{K}$, where $\mathbf{N}$ maps pixel coordinates to $[-1,1]$, and the lift appends a unit entry on the diagonal,
\begin{equation}
  \mathbf{N} = \begin{bmatrix} 2/W & 0 & -1 \\ 0 & 2/H & -1 \\ 0 & 0 & 1 \end{bmatrix},
  \qquad
  \operatorname{lift}(\bar{\mathbf{K}}) = \begin{bmatrix} \bar{\mathbf{K}} & \mathbf{0} \\ \mathbf{0}^\top & 1 \end{bmatrix}.
\end{equation}
With $\mathbf{W}_f$ the camera-to-world pose of frame $f$, the transform is $\mathbf{T}_f = \mathbf{W}_f^{-1}\mathbf{W}_0$, which maps point coordinates from the current camera $C_0$ to camera $C_f$.
The current camera thus serves as the reference frame, translations are in meters, and all tokens of a frame share the same projection.
The video autoencoder compresses the nine frames of a window to three latent frames, and the pose of each latent frame is taken at the first, fifth, and ninth frame of the window.
The dimension $d$ is that of one attention head, which is 128 for the 24 heads of the video expert, so $\hat{\mathbf{P}}_i$ applies the same $4\times4$ matrix to 32 groups of four dimensions.
Each video token $i$ of frame $f$ carries the projection $\mathbf{P}_i = \operatorname{lift}(\bar{\mathbf{K}})\,\mathbf{T}_f$, and with $\hat{\mathbf{P}}_i = \mathbf{I}_{d/4}\otimes\mathbf{P}_i$ the attention output of token $i$ is
\begin{equation}
  \label{eq:suppl_prope}
  \mathbf{o}_i = \hat{\mathbf{P}}_i \sum_j \operatorname{softmax}_j\Big(\tfrac{1}{\sqrt{d}}\,\mathbf{q}_i^\top \hat{\mathbf{P}}_i \hat{\mathbf{P}}_j^{-1} \mathbf{k}_j\Big)\, \hat{\mathbf{P}}_j^{-1} \mathbf{v}_j ,
\end{equation}
where $\mathbf{q}_i$, $\mathbf{k}_j$, and $\mathbf{v}_j$ are the query, key, and value of one head.

The queries and keys in \cref{eq:suppl_prope} are those after the 3D RoPE of Wan2.2, so the projective transform is applied after RoPE.
With $\tilde{\mathbf{q}}_i$ and $\tilde{\mathbf{k}}_j$ the query and key before RoPE and $\mathbf{R}_i$ the RoPE rotation at the temporal and spatial position of token $i$, the attention logit is
\begin{equation}
  \label{eq:suppl_logit}
  \tfrac{1}{\sqrt{d}}\,\tilde{\mathbf{q}}_i^\top \mathbf{R}_i^\top\, \hat{\mathbf{P}}_i \hat{\mathbf{P}}_j^{-1}\, \mathbf{R}_j \tilde{\mathbf{k}}_j .
\end{equation}
The transform acts only on the attention among video tokens inside the egocentric view.
Tokens outside this view, robot clips, clips without calibration, and clips with a static camera use $\hat{\mathbf{P}}_i = \mathbf{I}$, for which \cref{eq:suppl_logit} reduces to the attention of Wan2.2, $\tfrac{1}{\sqrt{d}}\,\tilde{\mathbf{q}}_i^\top \mathbf{R}_i^\top \mathbf{R}_j \tilde{\mathbf{k}}_j$.
The original PRoPE~\cite{li2025prope} splits the dimensions of each head into two halves, one for the projective transform and one for a 2D RoPE on the image plane.
It uses the block-diagonal matrix
\begin{equation}
  \mathbf{D}_i = \begin{bmatrix} \mathbf{I}_{d/8}\otimes\mathbf{P}_i & \mathbf{0} \\ \mathbf{0} & \mathbf{R}^{\text{2D}}_i \end{bmatrix}
\end{equation}
in place of $\hat{\mathbf{P}}_i$ in \cref{eq:suppl_prope}, so that each of the two encodings receives $d/2$ dimensions.
Our variant does not split the dimensions.
It keeps the 3D RoPE of Wan2.2 on all dimensions and applies the projective transform after it, so the query, the key, and the value of one head are transformed as
\begin{equation}
  \tilde{\mathbf{q}}_i \mapsto \hat{\mathbf{P}}_i^{\top}\mathbf{R}_i\tilde{\mathbf{q}}_i , \qquad
  \tilde{\mathbf{k}}_j \mapsto \hat{\mathbf{P}}_j^{-1}\mathbf{R}_j\tilde{\mathbf{k}}_j , \qquad
  \mathbf{v}_j \mapsto \hat{\mathbf{P}}_j^{-1}\mathbf{v}_j ,
\end{equation}
and the attention output of token $i$ is multiplied by $\hat{\mathbf{P}}_i$.
The inner product of the transformed query and key gives the logit of \cref{eq:suppl_logit}.
The projective matrix is not orthogonal, so the query uses its transpose and the key its inverse, whereas the RoPE rotation is orthogonal and enters both in the same form.
The 3D RoPE keeps all 128 dimensions, with 44 for time, 42 for height, and 42 for width as in Wan2.2, and the projective transform covers the same 128 dimensions.
This keeps the positional encoding of the pretrained video model unchanged, so its weights can be used without modification.

\section{Data processing}
This section expands the data processing paragraph of Sec.~3.2.
\Cref{tab:suppl:robot_sources} lists the robot sources of the robot reference in Sec.~5 with their hours before and after filtering.

\begin{table}[t]
  \centering
  \caption{\textbf{Robot data sources.} Hours before and after filtering for the robot reference of Sec.~5. For Galaxea we use the part without mobile manipulation.}
  \label{tab:suppl:robot_sources}
  \small
  \setlength{\tabcolsep}{4pt}
  \begin{tabular*}{\linewidth}{@{\extracolsep{\fill}}lrrr@{}}
    \toprule
    Source & Raw (h) & Kept (h) & Kept (\%) \\
    \midrule
    InternData-A1~\cite{tian2025interndataa1} & 3,528.3 & 3,375.5 & 95.7 \\
    AgiBotWorld~\cite{agibotworld2025} & 2,358.6 & 1,698.2 & 72.0 \\
    ABC-130K~\cite{allshire2026abc} & 3,533.3 & 2,587.9 & 73.2 \\
    RoboCOIN~\cite{wu2025robocoin} & 533.2 & 485.8 & 91.1 \\
    Galaxea~\cite{jiang2025galaxea} & 215.3 & 113.0 & 52.5 \\
    \midrule
    Total & 10,168.7 & 8,260.4 & 81.2 \\
    \bottomrule
  \end{tabular*}
\end{table}

\subsection{Filters for egocentric data}
Every egocentric source passes the same filters after its hands and cameras are converted to wrist and camera poses.
\begin{itemize}
  \item \textbf{Hand tracking.} An episode is kept only if at least one hand is tracked for more than 1\,s and over 70\% of its duration.
  \item \textbf{Static episodes.} An episode is dropped if, for both hands, the variance of the wrist position stays below $5\times10^{-4}$\,m$^2$ and the variance of the wrist rotation stays below 0.1\,rad$^2$.
  \item \textbf{Trajectory outliers.} Abrupt jumps in the hand and camera trajectories are removed. For each frame, we fit one line to the 0.5\,s before it and one to the 0.5\,s after it and extrapolate both to the frame. The frame is a jump candidate if the two extrapolations agree while the frame deviates from them. For translation, the extrapolations must differ by at most 0.2\,m and the frame must deviate by more than 0.1\,m. For rotation, the two values are 0.2\,rad and 1.0\,rad. A candidate is confirmed as a jump only if the acceleration or the jerk from finite differences of the raw trajectory also exceeds a bound, which is 10\,m/s$^2$ or 100\,m/s$^3$ for translation and 100\,rad/s$^2$ or 1000\,rad/s$^3$ for rotation.
  \item \textbf{Camera motion.} Episodes whose camera moves more than 1\,m are dropped.
  \item \textbf{Static ends.} Long static segments at the start and end of each episode are trimmed with an adaptive threshold.
\end{itemize}

\begin{table*}[t]
  \centering
  \caption{\textbf{Lens handling for Gen-HumanEgo.} LIBERO-Plus success rate in percent after 10k pretraining steps on Gen-HumanEgo alone.}
  \label{tab:suppl:undistort}
  \small
  \setlength{\tabcolsep}{6pt}
  \begin{tabular*}{\linewidth}{@{\extracolsep{\fill}}lcccccccc@{}}
    \toprule
    Frames & Camera & Robot & Language & Light & Background & Noise & Layout & Total \\
    \midrule
    Fisheye, as recorded & 65.04 & 49.03 & 86.60 & 89.75 & 59.01 & 80.95 & 77.64 & 72.49 \\
    Pinhole, 100$^\circ$ & 75.86 & 52.26 & 90.37 & 89.23 & 51.86 & 81.82 & 80.92 & 75.10 \\
    Pinhole, 120$^\circ$ & 59.35 & 54.84 & 88.35 & 94.66 & 56.04 & 75.83 & 80.85 & 72.66 \\
    \bottomrule
  \end{tabular*}
\end{table*}
\subsection{Hands and cameras for video-only sources}
Ego4D and Egocentric-10K contain only video.
We segment the hands with SAM3~\cite{sam3} and reconstruct world-space MANO~\cite{romero2017mano} hands and camera trajectories with HaWoR~\cite{zhang2025hawor}.
The reconstructed clips are then split into windows of 25.6\,s, and a window is rejected if a wrist moves faster than 3\,m/s or if the boxes of the two hands overlap by at least half of the smaller box.
Over 90\% of the rejected windows are caused by wrist jumps.
Of the 13.7k raw hours, 8.1k hours are reconstructed and 1.45k hours are kept.
We annotate the subtasks of each clip with GPT-6.1 Sol at medium reasoning effort.
Frames are sampled at 2\,FPS and arranged into contact sheets with a visible timestamp on each frame, and the model returns a list of segments with start time, end time, and a short description.
The prompt follows a public guide on annotating subtasks in robot video~\cite{macrodata2026subtasks} and is given below.

\begin{quote}
\footnotesize\ttfamily\raggedright
Reconstruct the sequence of manipulation events in this robot video from the timestamped contact sheets.\par
\smallskip
Return only JSON with this shape:\par
\{"segments":[\{"start\_sec":0.0, "end\_sec":1.0, "subtask":"short action description"\}]\}\par
\smallskip
Rules:\par
- Segment only completed robot manipulation events, not every visible movement.\par
- Good boundaries happen when a held object changes, an object is placed or released, a tool starts/stops changing a surface, a container/door/lid opens or closes, or contents move between containers.\par
- Do not split approach, grasp adjustment, small repositioning, and retreat unless the world state changes.\par
- Do not merge separate pick/place/open/close/pour/wipe events when they complete different states.\par
- Most segments should be 2-10 seconds. Shorter segments are okay only for fast pick, place, open, close, or release events.\par
- Use the visible timestamps for start\_sec and end\_sec.\par
- Ignore label wording quality; prioritize temporally correct boundaries.
\end{quote}

\subsection{Lens undistortion and field of view}
\begin{figure}[t]
  \centering
  \includegraphics[width=0.62\linewidth]{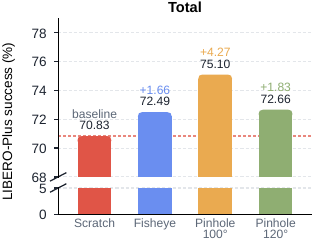}
  \caption{\textbf{Lens handling for Gen-HumanEgo.} Total LIBERO-Plus success after 10k pretraining steps on Gen-HumanEgo alone. Training from scratch is the baseline.}
  \label{fig:suppl_lens}
\end{figure}

Gen-HumanEgo is recorded with a fisheye lens, whose distortion differs from the pinhole cameras of the robot benchmarks.
We therefore pretrain on this source alone for 10k steps in versions that differ only in how the lens is handled, with all other settings unchanged.
\Cref{tab:suppl:undistort} reports the results.
Undistorting the frames to a pinhole camera with a 100$^\circ$ field of view raises the total success rate from 72.49\% to 75.10\%.
With a 120$^\circ$ field of view the total is 72.66\%, close to the fisheye version, as shown in \cref{fig:suppl_lens}.
A possible explanation is that, at a fixed input resolution, a narrower field of view gives the hands and the manipulated objects more pixels, and that a pinhole projection at 120$^\circ$ stretches the periphery of the image and shrinks its center, where most of the manipulation takes place.
The 100$^\circ$ version is also closer to the field of view of the other sources and to the cameras of the benchmarks.
Ego4D and Egocentric-10K are undistorted to the same 100$^\circ$ pinhole camera.
\Cref{tab:suppl:fov} lists the field of view of every source as it enters the corpus.
The sources differ in aspect ratio, so sources with the same horizontal field of view differ in the vertical one.
For training, each egocentric frame is resized without cropping to the region of the canvas that holds the egocentric view, so the field of view in \cref{tab:suppl:fov} is also that of the frames seen by the model, and the intrinsics used for camera conditioning are scaled to this region along each axis.
All sources except the Scale subset of EgoVerse have a horizontal field of view between 100$^\circ$ and 105$^\circ$, so the 100$^\circ$ pinhole version of Gen-HumanEgo matches the rest of the corpus.
The Scale subset is wider at 122.77$^\circ$, and MicroAGI and OpenAoE contain some recordings as narrow as 70$^\circ$.

\begin{table}[t]
  \centering
  \caption{\textbf{Field of view of each source.} Horizontal and vertical field of view in degrees of the frames used for pretraining.}
  \label{tab:suppl:fov}
  \small
  \begin{tabular*}{\linewidth}{@{\extracolsep{\fill}}lcc@{}}
    \toprule
    Source & Horizontal & Vertical \\
    \midrule
    EgoDex & 105.00 & 72.49 \\
    EgoVerse, Aria & 100.42 & 84.01 \\
    EgoVerse, Mecka & 103.21 & 70.81 \\
    EgoVerse, Scale & 122.77 & 97.47 \\
    EgoVerse, MicroAGI & 104.45 & 71.94 \\
    EgoVerse, Lightwheel & 101.20 & 85.43 \\
    EgoStandard & 101.20 & 85.40 \\
    Gen-HumanEgo, undistorted & 100.00 & 88.15 \\
    OpenAoE & 103.61 & 73.63 \\
    EgoPro & 101.22 & 85.45 \\
    Ego4D, undistorted & 100.00 & 83.58 \\
    Egocentric-10K, undistorted & 100.00 & 67.67 \\
    \bottomrule
  \end{tabular*}
\end{table}

\begin{table*}[t]
  \centering
  \caption{\textbf{LIBERO-Plus results of the studies of Sec.~4 on each perturbation dimension.} Success rate in percent. Pretraining runs for 10k steps unless a length is given.}
  \label{tab:suppl:study_dims}
  \small
  \setlength{\tabcolsep}{5pt}
  \begin{tabular*}{\linewidth}{@{\extracolsep{\fill}}llcccccccc@{}}
    \toprule
    Study & Pretraining & Camera & Robot & Language & Light & Background & Noise & Layout & Total \\
    \midrule
    -- & None, from scratch & 68.23 & 44.26 & 86.86 & 88.53 & 49.72 & 80.45 & 75.93 & 70.83 \\
    \midrule
    Q1 & Per-frame camera & 72.17 & 52.90 & 90.57 & 92.38 & 57.53 & 84.82 & 79.87 & 75.93 \\
       & EEF-local & 72.61 & 46.97 & 89.72 & 88.27 & 55.11 & 84.38 & 80.39 & 74.24 \\
       & Chunk-start camera & 69.29 & 49.16 & 87.18 & 88.62 & 55.67 & 79.45 & 80.20 & 72.94 \\
    \midrule
    Q2 & EEF only & 69.79 & 54.77 & 91.48 & 91.94 & 56.69 & 82.57 & 77.84 & 75.17 \\
       & EEF and human joints & 77.42 & 51.48 & 89.07 & 89.49 & 53.44 & 84.07 & 79.67 & 75.40 \\
       & EEF and IK joints & 58.85 & 44.77 & 87.25 & 87.74 & 50.46 & 74.70 & 77.64 & 68.80 \\
    \midrule
    Q3 & Video and actions, 10k & 72.17 & 52.90 & 90.57 & 92.38 & 57.53 & 84.82 & 79.87 & 75.93 \\
       & Video and actions, 20k & 70.48 & 52.84 & 93.23 & 95.27 & 61.52 & 85.26 & 80.85 & 77.04 \\
       & Video and actions, 30k & 68.86 & 54.45 & 93.17 & 95.88 & 58.64 & 88.19 & 83.21 & 77.61 \\
       & Video only, 10k & 59.66 & 49.94 & 91.67 & 89.14 & 51.86 & 70.96 & 79.61 & 70.42 \\
       & Video only, 20k & 61.16 & 48.00 & 91.80 & 90.37 & 51.58 & 70.58 & 75.87 & 69.86 \\
       & Video only, 30k & 61.73 & 46.65 & 87.31 & 86.60 & 49.07 & 69.71 & 74.62 & 68.03 \\
       & Video only at $1\times10^{-5}$, 10k & 67.48 & 43.68 & 89.59 & 90.11 & 49.26 & 79.45 & 78.36 & 71.38 \\
       & Video only at $1\times10^{-5}$, 20k & 69.92 & 48.06 & 93.69 & 93.08 & 53.81 & 80.89 & 76.79 & 73.89 \\
       & Video only at $1\times10^{-5}$, 30k & 70.29 & 48.06 & 92.52 & 92.73 & 54.55 & 81.45 & 78.82 & 74.21 \\
    \midrule
    Q4 & Raw egocentric, 10k & 71.98 & 55.29 & 88.55 & 91.86 & 59.94 & 84.95 & 79.41 & 76.11 \\
       & Raw egocentric, 20k & 68.23 & 56.65 & 92.65 & 90.98 & 72.30 & 82.82 & 78.89 & 77.16 \\
       & Raw egocentric, 30k & 63.16 & 58.32 & 90.96 & 91.94 & 66.73 & 81.76 & 80.33 & 75.91 \\
       & Ego-to-robot, 10k & 60.85 & 62.06 & 92.00 & 92.47 & 62.27 & 80.07 & 80.39 & 75.60 \\
       & Ego-to-robot, 20k & 58.54 & 62.26 & 92.52 & 93.17 & 68.03 & 79.64 & 81.25 & 76.10 \\
       & Ego-to-robot, 30k & 58.79 & 59.61 & 90.83 & 93.52 & 70.54 & 79.58 & 77.77 & 75.24 \\
    \midrule
    Q5 & Without PRoPE & 56.04 & 53.48 & 91.22 & 92.29 & 62.08 & 72.20 & 81.90 & 72.32 \\
       & With PRoPE & 66.23 & 53.03 & 92.00 & 91.77 & 62.36 & 81.39 & 81.51 & 75.37 \\
    \bottomrule
  \end{tabular*}
\end{table*}
\subsection{Sampling and normalization}
Actions are normalized per source with the 1st and 99th percentiles.
The text prompt states whether the video is recorded from a human or a robot point of view.
The prompt for egocentric data is
\begin{quote}
\footnotesize\ttfamily\raggedright
A video recorded from a human's point of view executing the following instruction: \{instruction\}
\end{quote}
and the prompt for robot data is
\begin{quote}
\footnotesize\ttfamily\raggedright
A video recorded from a robot's point of view executing the following instruction: \{instruction\}
\end{quote}

\section{Joint labels and ego-to-robot data}
This section describes the two kinds of labels that we derive for the studies of Sec.~4.

\subsection{SKEL fitting for EgoPro and EgoStandard}
The joint supervision study of Sec.~4.2 fits the human bodies of EgoPro and EgoStandard to the SKEL model~\cite{keller2023skel}.
Both sources provide 22 body joints per frame with positions, rotations, and validity flags, together with the bone offsets of the rest pose.

\paragraph{Fitting.}
For each recording, we first estimate the 10 shape parameters of SKEL and the rotation of the rest frame from the rest skeleton.
SKEL provides a male and a female body model. We estimate these parameters with each of the two and keep the model whose rest joints are closer to the rest skeleton of the source. The choice is purely geometric, and the result is shared by all frames of the recording.
For each frame, we then optimize the 46 pose parameters and the root translation.
The pose is initialized from the source joint rotations and the translation from the pelvis, and the optimization runs 800 steps of Adam followed by at most 200 iterations of L-BFGS.
The objective is
\begin{equation}
  \begin{aligned}
  \mathcal{L} ={}& \mathcal{L}_\text{body} + \mathcal{L}_\text{arm} + 0.02\,\mathcal{L}_\text{wrist} + 0.01\,\mathcal{L}_\text{shoulder} \\
  & + 10^{-5}\,\mathcal{L}_\text{smooth} + 10^{-7}\,\mathcal{L}_\text{prior} .
  \end{aligned}
\end{equation}
Here $\mathcal{L}_\text{body}$ is the mean squared distance between 13 points of the SKEL skeleton and the corresponding source joints, and $\mathcal{L}_\text{arm}$ is the same distance over the arm joints alone, which gives the arms a higher weight.
$\mathcal{L}_\text{wrist}$ and $\mathcal{L}_\text{shoulder}$ are the mean squared differences between the fitted and the source rotation matrices of the wrists and shoulders.
With $\mathbf{q}_t\in\mathbb{R}^{43}$ the 46 pose parameters of frame $t$ without the three of the root rotation, the last two terms are
\begin{equation}
\begin{aligned}
  \mathcal{L}_\text{smooth} &= \frac{1}{43}\operatorname*{mean}_{t}\,\bigl\|\mathbf{q}_{t+1}-\mathbf{q}_t\bigr\|^2 , \\
  \mathcal{L}_\text{prior} &= \frac{1}{43}\operatorname*{mean}_{t}\,\bigl\|\mathbf{q}_t\bigr\|^2 .
\end{aligned}
\end{equation}
Every term is averaged over the frames and joints with valid source observations.

\paragraph{Arm angles.}
From the fitted pose we take seven angles for each arm, namely three rotation components of the shoulder, elbow flexion, forearm pronation and supination, wrist flexion, and wrist deviation.
They are absolute angles in radians and fill the joint dimensions of the left and right arm in the layout of \cref{tab:suppl_layout}.
The targets of an action chunk are obtained by interpolating the angles at the 32 future action steps.

\paragraph{Quality control.}
An arm is supervised at a frame only if its source shoulder, elbow, and wrist are valid, their position errors after fitting are at most 50, 30, and 20\,mm, and the wrist orientation error is at most 5$^\circ$.
The seven angles are wrapped to their principal range, and if any angle changes by more than 25$^\circ$ between two consecutive frames, all 32-step windows that cross this step are removed.
Dimensions that fail these checks are excluded from the loss in the same way as missing dimensions.
Before the thresholds are applied, the mean position errors of the shoulder, elbow, and wrist are 12.1, 7.9, and 3.0\,mm on EgoPro and 11.7, 8.1, and 3.2\,mm on EgoStandard, and the mean wrist orientation errors are 0.25$^\circ$ and 0.30$^\circ$.
These averages cover all arms with valid source joints in the 5,377 fitted recordings of EgoPro and the 26,116 of EgoStandard.
Both arms pass the checks in 91.1\% of the fitted frames of EgoPro and 93.0\% of those of EgoStandard.
\paragraph{Normalization.}
The joint dimensions are normalized like the other action dimensions, with the 1st and 99th percentiles of each source mapped to $[-1,1]$.
The percentiles are computed separately for each of the 32 predicted steps and each of the seven angles of an arm, and invalid entries are excluded from the statistics.
The difference between the two percentiles is bounded below by 0.1\,rad, so that joints with a small range of motion are not amplified.
The normalized values are not clipped.
\paragraph{Inverse-kinematics baseline.}
The variant with Franka joint labels in Sec.~4.2 fills the same joint slots with the seven joint angles of a Franka Emika Panda arm instead of the SKEL angles.
The inverse-kinematics solver referred to in Sec.~4.2 is the solver of our ego-to-robot pipeline, and no separate solver is used.
The angles come from the kinematic alignment of \cref{sec:suppl:data:ego2robot} and the inverse kinematics of \cref{alg:suppl_ik}, applied with the Franka arm only.
All other labels, the pretraining settings, and the training windows are unchanged, and frames without an accepted solution are excluded from the loss.

\subsection{Ego-to-robot rendering}
\label{sec:suppl:data:ego2robot}
We build the ego-to-robot data of Sec.~4.3 ourselves from EgoDex and EgoVerse.
Each human clip is retargeted to 15 robot arms, which are Franka Emika Panda, UR5e, UR10e, uFactory xArm7, Flexiv Rizon4, Rethink Sawyer, Kinova Gen3, Kinova Jaco2, KUKA iiwa14, Trossen ViperX 300s, Trossen WidowX 250s, I2RT YAM, AgileX Piper, ARX L5 and AgileX Mobile ALOHA.
The conversion follows Ego2Robot~\cite{ego2robot2026} and Qwen-RobotManip~\cite{yuan2026qwenrobotmanip} and has three stages.

\paragraph{Action alignment.}
The wrist pose of each hand is taken as the target pose of the corresponding end effector and is expressed in the current camera frame, and the gripper opening follows Eq.~(1).

\begin{figure*}[t]
  \centering
  \includegraphics[width=\linewidth]{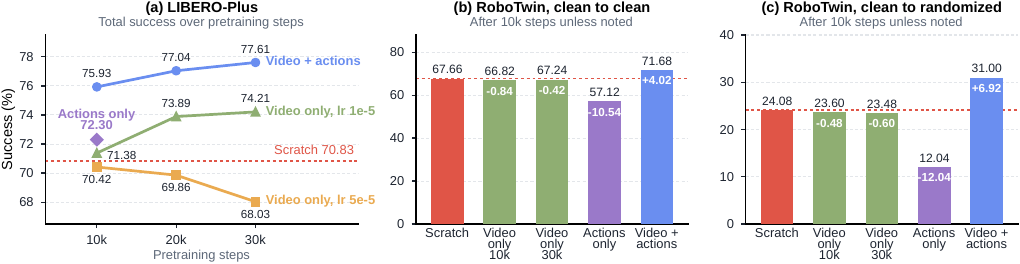}
  \caption{\textbf{Video-only and action-only pretraining.} (a) LIBERO-Plus success after 10k, 20k, and 30k pretraining steps, with action-only pretraining at 10k steps. (b, c) RoboTwin success in the clean-to-clean and clean-to-randomized settings, with the difference to training from scratch inside each bar. Video-only pretraining on RoboTwin uses a learning rate of $1\times10^{-5}$.}
  \label{fig:suppl_videoonly}
\end{figure*}
\paragraph{Kinematic alignment.}
For each arm, we search for a base pose from which the robot can track the whole end-effector trajectory.
The robot model is loaded in MuJoCo~\cite{todorov2012mujoco} with its joint limits and collision geometry.
An outer search proposes base candidates, and an inner solver fixes each base and solves inverse kinematics along the trajectory.
The search proceeds from a coarse to a medium stage with progressively denser frames, and a candidate is kept only if it satisfies criteria on tracking error, joint limits, joint discontinuity, and trajectory completion.
The bases of the two arms are then paired, pairs that violate a minimum separation or cause collisions between the arms are rejected, and the remaining pairs are ranked by motion quality and by how little the base and the proximal links intrude into the image.
The minimum horizontal distance between the two bases is 0.30\,m, and the collision check replays the joint trajectories of both arms together in one model.
The full trajectory is solved for the pairs in this order, and the first pair that passes all checks is used.

\begin{algorithm}[t]
\caption{Inverse kinematics of the ego-to-robot pipeline for one arm and a fixed base.}
\label{alg:suppl_ik}
\begin{algorithmic}[1]
\Require target positions $\mathbf{p}_t$ of the end effector for frames $t=1,\dots,T$, an initial configuration $\mathbf{q}_0$, the iteration limit $K$, and the tolerance $\epsilon$
\Ensure joint angles $\mathbf{q}_t$ for every frame
\For{$t = 1,\dots,T$}
  \State $\mathbf{q} \gets \mathbf{q}_{t-1}$
  \For{$k = 1,\dots,K$}
    \State $\mathbf{e} \gets \mathbf{p}_t - \mathbf{x}(\mathbf{q})$, with $\mathbf{x}(\mathbf{q})$ the end-effector position of the robot and $\mathbf{J}$ its position Jacobian
    \If{$\lVert\mathbf{e}\rVert < \epsilon$} \textbf{break} \EndIf
    \State $\lambda \gets 1.5\times10^{-3}\,\bigl(1 + 8\max(0,\, 0.12 - \lVert\mathbf{e}\rVert)\bigr)$
    \State $\mathbf{J}^{\#} \gets \mathbf{J}^{\top}(\mathbf{J}\mathbf{J}^{\top} + \lambda\mathbf{I})^{-1}$
    \State $\Delta\mathbf{q} \gets \mathbf{J}^{\#}\mathbf{e} + (\mathbf{I} - \mathbf{J}^{\#}\mathbf{J})\,\mathbf{g}(\mathbf{q})$
    \State $\mathbf{q} \gets \mathbf{q} + \mathrm{clip}(\Delta\mathbf{q}, \pm0.30\,\text{rad})$
  \EndFor
  \State $\mathbf{q}_t \gets \mathbf{q}$
\EndFor
\end{algorithmic}
\end{algorithm}
\paragraph{Inverse kinematics.}
\Cref{alg:suppl_ik} summarizes the solver.
For a fixed base, each frame is solved by damped least squares on the position Jacobian of the robot hand and starts from the solution of the previous frame.
The update tracks the target position only.
In the null space of this task, a secondary term $\mathbf{g}(\mathbf{q})$ keeps the joints away from their limits and close to the previous and the home configurations, which resolves the redundancy of seven-axis arms.
The damping is $1.5\times10^{-3}$ and grows to at most about twice this value as the position error falls below 12\,cm, and each update is clipped to 0.30\,rad per joint.
In the full stage, every frame is solved with at most $K=80$ iterations, which stop once the position error is below $\epsilon = 8$\,mm.
The rotation enters only through the acceptance test.
A frame is accepted if the position error is at most 5\,cm, the rotation error with respect to the target is at most 30$^\circ$, and no joint moves by more than 0.35\,rad from the previous frame.
The coarse and medium stages solve every 10th and every 4th frame with 28 and 40 iterations, and their thresholds are 8 and 6\,cm for position and 50$^\circ$ and 40$^\circ$ for rotation.

\paragraph{Visual alignment.}
We segment the human with SAM3~\cite{sam3} and remove it from the video with ProPainter~\cite{zhou2023propainter}.
The robot is rendered from the original camera viewpoint with the selected bases and joint trajectories and is composited into the inpainted scene with depth-aware occlusion.
The estimated scene depth is calibrated with the metric hand keypoints, object masks constrain the occlusion decisions, and temporal hysteresis reduces unstable changes of visibility across frames.

\paragraph{Labels.}
The supervised end-effector pose of a rendered clip is the smoothed target derived from the human wrist, which is the pose that the inverse kinematics tracks.
In the study of Sec.~4.3, training windows are sampled at random from the rendered clips of all 15 arms.
Every rendered clip provides the end-effector pose of each arm in the current camera frame, the joint angles in the order of each robot, and a gripper opening in $[0,1]$.
We map the end-effector poses and grippers into the 80-dimensional action space of Sec.~3.1, and joint angles go to the joint dimensions as absolute radians, with the seventh joint masked for six-axis arms.
The study of Sec.~4.3 supervises only the end-effector poses and the gripper openings, and the joint angles are not supervised there.
Because rendering needs an inverse kinematics solution for every frame, we apply all filters of Sec.~C.1 plus a check for joint jumps between consecutive solutions.
These are the extra filters referred to in the human appearance study of Sec.~4.3.
Episodes without a valid window of 32 actions are dropped, which removes 16,586 episodes and keeps 5,614.6 of the 5,633.8 rendered hours.
These hours count each robot version of a clip separately. The versions that fail the kinematic checks and the filters are removed, so the rendered hours stay far below 15 times those of the underlying human video.
\paragraph{Filtering.}
The rendered clips pass the same jump rule as the SKEL labels.
If any joint changes by more than 25$^\circ$ between two consecutive frames, all 32-step windows that cross this step are removed.
The filter also bounds the wrist speed at 1.5\,m/s and 360$^\circ$/s and requires that at least one hand has a valid pose in more than 70\% of the frames.

\section{Full results}
\Cref{tab:suppl:study_dims} reports the LIBERO-Plus results of every study of Sec.~4 on the seven perturbation dimensions.

\section{Additional analyses}

\subsection{Video-only pretraining at the learning rate of prior work}
The comparison in Q3 uses a learning rate of $5\times10^{-5}$ for both video-only and joint pretraining.
Prior work that pretrains the video model alone uses a lower rate, and we therefore repeat video-only pretraining at $1\times10^{-5}$, which matches the video-only stages of VPP2 and Ego4WAM~\cite{guo2026vpp2,sun2026ego4wam}.
All other settings are unchanged.
\Cref{tab:suppl:videoonly} reports the results.
At the lower rate, video-only pretraining improves over training from scratch at every length, in line with Ego4WAM~\cite{sun2026ego4wam}, but it remains 3.2 to 4.6 points below joint pretraining.
At 30k steps it recovers about half of the gain of joint pretraining, 3.38 against 6.78 points over training from scratch.
On RoboTwin, video-only pretraining at the lower rate brings no gain, as shown in \cref{tab:suppl:robotwin_study}.
We also pretrain with the action loss alone by setting $\lambda_\text{v}=0$ and keeping all other settings.
After 10k steps this run reaches 72.30\% on LIBERO-Plus, which is 1.47 points above training from scratch and 3.63 points below joint pretraining.
On RoboTwin it reaches 57.12\% and 12.04\% in the two settings, below training from scratch at 67.66\% and 24.08\%.
\Cref{fig:suppl_videoonly} shows the results on both benchmarks.

\begin{table}[t]
  \centering
  \caption{\textbf{Video-only pretraining at two learning rates and action-only pretraining.} Success on LIBERO-Plus after 10k, 20k, and 30k pretraining steps. Training from scratch reaches 70.83.}
  \label{tab:suppl:videoonly}
  \small
  \setlength{\tabcolsep}{4.5pt}
  \begin{tabular*}{\linewidth}{@{\extracolsep{\fill}}lcccc@{}}
    \toprule
    Pretraining & Learning rate & 10k & 20k & 30k \\
    \midrule
    Video and actions & $5\times10^{-5}$ & 75.93 & 77.04 & 77.61 \\
    Video only & $5\times10^{-5}$ & 70.42 & 69.86 & 68.03 \\
    Video only & $1\times10^{-5}$ & 71.38 & 73.89 & 74.21 \\
    Actions only & $5\times10^{-5}$ & 72.30 & -- & -- \\
    \bottomrule
  \end{tabular*}
\end{table}

\subsection{Random masking of the agent view on LIBERO-Plus}
Most of the egocentric data is recorded by a head camera alone. Only EgoPro provides a wrist camera, and it accounts for about 4\% of the processed hours, so the model sees few wrist views during pretraining.
The camera perturbations of LIBERO-Plus change only the main camera, so under these perturbations the wrist camera is the undisturbed view and success depends on how well the policy uses it.
The egocentric run is less stable under them than the robot run.
Without the masking, success under camera changes varies between 48.34\% and 74.55\% across the checkpoints of the egocentric run, while it stays between 72.23\% and 75.42\% for the robot run.

\paragraph{Attention analysis.}
We measure how the action expert distributes its attention over the two cameras after post-training.
We record the observations of 128 LIBERO-Plus rollouts from 32 tasks, four with camera perturbations and four with language perturbations in each suite, and replay the same 768 replanning steps through every model.
For each step we take the attention weights from the action tokens to the video tokens of the current frame, averaged over heads, action tokens, and denoising steps, and report the share that falls on the wrist camera.
Averaged over all 30 layers of the action expert, this share is about 62\% for both runs, and the two runs differ in the last ten layers, which we report in \cref{tab:suppl:attn}.
Without the masking, the egocentric model gives 53.6\% and 48.5\% of this attention to the wrist camera after 30k and 50k pretraining steps, against 66.8\% and 67.2\% for the robot-pretrained model.
The egocentric model therefore uses the wrist camera less than the robot-pretrained model, which is consistent with a pretraining that rarely contains this view, and it has less to rely on when the main camera is perturbed.

\paragraph{Masking.}
To move the model toward the wrist camera, we mask the main camera view with a probability of 15\% for each training sample during LIBERO-Plus post-training.
The masked video tokens are excluded from attention and from the video loss, and the main camera image given to the vision-language encoder is set to zero.
Validation and evaluation use both views without masking.
The masking raises the wrist share of the egocentric model to 60.3\% and 55.7\%, and its success under camera changes rises from 48.34\% to 81.93\% at 30k steps and from 67.79\% to 84.74\% at 50k steps.
The wrist share of the robot-pretrained model also rises, from 66.8\% to 73.0\% and from 67.2\% to 68.8\%, together with its success under camera changes.

\begin{table}[t]
  \centering
  \caption{\textbf{Attention to the wrist camera and success under camera changes.} Share of the attention of the action expert to the current frame that falls on the wrist camera, in percent, over the last ten layers and 768 replanning steps, with the Camera dimension and the total of LIBERO-Plus.}
  \label{tab:suppl:attn}
  \small
  \setlength{\tabcolsep}{3pt}
  \begin{tabular*}{\linewidth}{@{\extracolsep{\fill}}lllccc@{}}
    \toprule
    Pretraining & Steps & Masking & Wrist & Camera & Total \\
    \midrule
    Egocentric & 30k & -- & 53.6 & 48.34 & 73.11 \\
               &     & 15\% & 60.3 & 81.93 & 77.98 \\
               & 50k & -- & 48.5 & 67.79 & 77.95 \\
               &     & 15\% & 55.7 & 84.74 & 80.66 \\
    \midrule
    Robot & 30k & -- & 66.8 & 75.17 & 81.00 \\
          &     & 15\% & 73.0 & 84.43 & 80.80 \\
          & 50k & -- & 67.2 & 72.23 & 81.87 \\
          &     & 15\% & 68.8 & 85.99 & 80.62 \\
    \bottomrule
  \end{tabular*}
\end{table}
\begin{table*}[t]
  \centering
  \caption{\textbf{Masking of the main camera during LIBERO-Plus post-training.} Success rate in percent for both runs of Sec.~5 with and without the masking.}
  \label{tab:suppl:mask}
  \small
  \setlength{\tabcolsep}{5pt}
  \begin{tabular*}{\linewidth}{@{\extracolsep{\fill}}lllcccccccc@{}}
    \toprule
    Pretraining & Steps & Masking & Camera & Robot & Language & Light & Background & Noise & Layout & Total \\
    \midrule
    Egocentric & 10k & -- & 67.42 & 52.32 & 91.02 & 92.64 & 65.61 & 83.57 & 80.26 & 75.91 \\
               &     & 15\% & 84.87 & 44.45 & 86.66 & 90.28 & 54.55 & 87.20 & 80.59 & 75.98 \\
               & 30k & -- & 48.34 & 61.16 & 90.96 & 94.05 & 72.68 & 71.58 & 79.48 & 73.11 \\
               &     & 15\% & 81.93 & 48.52 & 87.77 & 93.70 & 65.06 & 87.76 & 80.98 & 77.98 \\
               & 50k & -- & 67.79 & 61.42 & 88.42 & 92.47 & 71.84 & 83.01 & 82.95 & 77.95 \\
               &     & 15\% & 84.74 & 53.55 & 89.85 & 93.87 & 69.24 & 90.88 & 82.10 & 80.66 \\
               & 70k & -- & 74.55 & 61.29 & 91.28 & 94.05 & 73.42 & 87.07 & 82.82 & 80.42 \\
               &     & 15\% & 83.61 & 54.39 & 88.16 & 93.35 & 66.36 & 89.76 & 80.52 & 79.56 \\
               & 90k & -- & 66.29 & 59.48 & 91.48 & 92.64 & 74.91 & 83.32 & 83.28 & 78.33 \\
               &     & 15\% & 85.49 & 55.94 & 88.61 & 90.37 & 69.89 & 92.63 & 82.62 & 80.99 \\
    \midrule
    Robot & 10k & -- & 73.98 & 61.74 & 86.92 & 91.86 & 81.97 & 86.82 & 80.72 & 80.04 \\
          &     & 15\% & 83.24 & 48.00 & 82.69 & 93.43 & 81.13 & 88.51 & 81.11 & 79.16 \\
          & 30k & -- & 75.17 & 62.77 & 89.13 & 95.18 & 84.39 & 83.07 & 82.23 & 81.00 \\
          &     & 15\% & 84.43 & 51.68 & 85.30 & 92.47 & 86.80 & 88.01 & 81.51 & 80.80 \\
          & 50k & -- & 72.23 & 63.74 & 92.26 & 95.80 & 89.59 & 84.38 & 81.44 & 81.87 \\
          &     & 15\% & 85.99 & 53.35 & 84.12 & 91.94 & 87.27 & 87.63 & 78.62 & 80.62 \\
          & 70k & -- & 75.42 & 67.61 & 89.20 & 93.17 & 88.10 & 83.14 & 80.98 & 81.78 \\
          &     & 15\% & 87.55 & 58.45 & 89.79 & 97.20 & 88.10 & 92.19 & 81.97 & 84.45 \\
          & 90k & -- & 74.48 & 66.26 & 89.98 & 93.78 & 88.94 & 82.70 & 80.98 & 81.64 \\
          &     & 15\% & 82.68 & 57.81 & 89.00 & 96.15 & 88.38 & 89.51 & 79.74 & 82.59 \\
    \bottomrule
  \end{tabular*}
\end{table*}

\begin{figure}[t]
  \centering
  \includegraphics[width=\linewidth]{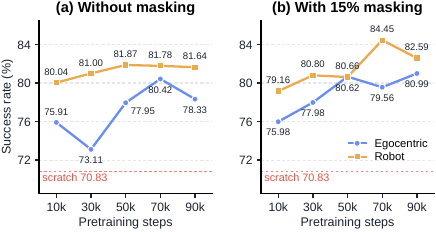}
  \caption{\textbf{Egocentric and robot pretraining without and with the masking.} Total LIBERO-Plus success of the two runs of Sec.~5 over pretraining steps. (a) Both runs post-trained without the masking. (b) Both runs post-trained with the 15\% masking.}
  \label{fig:suppl_mask}
\end{figure}

\paragraph{Results at every pretraining length.}
\Cref{tab:suppl:mask} reports both runs of Sec.~5 with and without the masking at every evaluated pretraining length, and \cref{fig:suppl_mask} compares the total success of the two runs without and with the masking.
With the egocentric checkpoint at 10k steps, the masking raises the Camera dimension by 17.5 points to 84.87\% and changes the total success rate from 75.91\% to 75.98\%, so its effect is concentrated on camera perturbations.
The masking raises success under camera changes in every case, by 9.1 to 33.6 points for the egocentric run and by 8.2 to 13.8 points for the robot run, and it lowers success under perturbations of the robot initial state by 3.5 to 13.7 points.
It also raises success under sensor noise in every case, by 1.7 to 16.2 points.
Under language and background perturbations it lowers success in most cases, by up to 8.1 and 11.1 points, and its effect on the light and layout dimensions is mixed and stays within about four points.
The gain of the masking is thus concentrated on perturbations of the main camera image, and the masking does not improve the other dimensions.
The instability of the egocentric run without the masking is the reason why the protocol of the main text applies the masking to the egocentric run only.
In total success, the masking changes the egocentric run by $-0.9$ to $+4.9$ points and the robot run by $-1.3$ to $+2.7$ points.
With the masking applied to both runs after 90k steps, the robot run reaches 82.59\%, and egocentric pretraining achieves 86\% of the improvement of robot pretraining, compared with 94\% under the protocol of the main text.
On RoboTwin, the two runs use the same post-training protocol without the masking, and egocentric pretraining achieves 83\% of the improvement of robot pretraining.

\subsection{RoboTwin results of the pretraining choices}
\Cref{tab:suppl:robotwin_study} reports RoboTwin results for the reference frame of Q1, the weight of the action loss, video-only pretraining, and action-only pretraining, together with the LIBERO-Plus totals of the same pretrained models.
All runs pretrain on EgoDex and EgoVerse for 10k steps unless a length is given.
The per-frame camera frame gives the highest success in both settings, 71.68\% and 31.00\%, followed by the chunk-start camera frame with 70.12\% and 30.40\%, and the EEF-local frame is lowest with 63.80\% and 24.26\%.
The per-frame camera frame is therefore also the best of the three on RoboTwin, while the order of the other two differs from that on LIBERO-Plus.
The weight of the action loss has a small effect on RoboTwin.
Across $\lambda_\text{a}=0.1$, $0.5$, and $1.0$, success varies by 1.2 points in the clean-to-clean setting and by 1.8 points in the clean-to-randomized setting.
On LIBERO-Plus the effect is larger, and success decreases from 75.93\% at $\lambda_\text{a}=0.1$ to 74.00\% at $0.5$ and 72.40\% at $1.0$.
Video-only pretraining at a learning rate of $1\times10^{-5}$ stays within one point of training from scratch in both settings at 10k and 30k steps.
Action-only pretraining, which sets $\lambda_\text{v}=0$, is the only choice that falls clearly below training from scratch on RoboTwin, by 10.5 and 12.0 points, although it is above training from scratch on LIBERO-Plus.
These runs use the RoboTwin settings of \cref{tab:suppl_posttrain} and the protocol of Sec.~5, in which end-effector and joint actions are trained together and the end-effector actions are executed.

\begin{table}[t]
  \centering
  \caption{\textbf{RoboTwin results of the pretraining choices.} Success rate in percent. C2C and C2R denote the clean-to-clean and clean-to-randomized settings of RoboTwin, and the last column is the total on LIBERO-Plus.}
  \label{tab:suppl:robotwin_study}
  \small
  \setlength{\tabcolsep}{3pt}
  \begin{tabular*}{\linewidth}{@{\extracolsep{\fill}}lccc@{}}
    \toprule
    Pretraining & C2C & C2R & LIBERO-Plus \\
    \midrule
    None, from scratch & 67.66 & 24.08 & 70.83 \\
    \midrule
    Per-frame camera, $\lambda_\text{a}=0.1$ & 71.68 & 31.00 & 75.93 \\
    Chunk-start camera, $\lambda_\text{a}=0.1$ & 70.12 & 30.40 & 72.94 \\
    EEF-local, $\lambda_\text{a}=0.1$ & 63.80 & 24.26 & 74.24 \\
    \midrule
    Per-frame camera, $\lambda_\text{a}=0.5$ & 71.24 & 29.18 & 74.00 \\
    Per-frame camera, $\lambda_\text{a}=1.0$ & 70.52 & 30.78 & 72.40 \\
    \midrule
    Video only at $1\times10^{-5}$, 10k & 66.82 & 23.60 & 71.38 \\
    Video only at $1\times10^{-5}$, 30k & 67.24 & 23.48 & 74.21 \\
    Actions only, 10k & 57.12 & 12.04 & 72.30 \\
    \bottomrule
  \end{tabular*}
\end{table}

\section{Results on other benchmarks}

\subsection{RoboDojo}
We also post-train the egocentric-pretrained model on RoboDojo~\cite{chen2026robodojo}, which evaluates 42 simulated tasks in six categories.
\Cref{tab:suppl:robodojo} compares it with the results reported by InternW0-$\Delta$~\cite{miao2026internw0delta} for models pretrained on robot data.
Our model, which sees no robot data before post-training, reaches a success rate of 7.38\% and a score of 12.53, above Fast-WAM and below OpenWAM-$\alpha$ and InternW0-$\Delta$.
\Cref{tab:suppl:robodojo_settings} lists the post-training settings.
The actions are expressed for each arm as the translation and rotation relative to the start of the chunk together with the gripper.
\begin{table}[t]
  \centering
  \caption{\textbf{Post-training settings on RoboDojo.}}
  \label{tab:suppl:robodojo_settings}
  \footnotesize
  \setlength{\tabcolsep}{3pt}
  \begin{tabular*}{\linewidth}{@{\extracolsep{\fill}}ll@{}}
    \toprule
    Setting & Value \\
    \midrule
    Initialization & Egocentric model, 90k steps \\
    Training data & 35 tasks, 100 demonstrations each \\
    Frames & 1.86M at 25\,Hz \\
    Cameras & Head and two wrist \\
    Video resolution & $384\times256$, three views \\
    Frames and action horizon & 9 and 32 \\
    Control space & End effector, 14 dimensions \\
    Normalization & Z-score \\
    Data augmentation & Color jitter \\
    \midrule
    Global batch size & 512 \\
    Optimizer & AdamW, $\beta_1=0.9$, $\beta_2=0.95$ \\
    Learning rate & $5\times10^{-5}$ \\
    Learning-rate schedule & 5\% warm-up, cosine decay to 1\% \\
    Weight decay & $1\times10^{-2}$ \\
    Gradient clipping & 1.0 \\
    Mixed precision & bfloat16 \\
    Video and action weights & 0.5 and 1.0 \\
    \bottomrule
  \end{tabular*}
\end{table}
\paragraph{Evaluation.}
The evaluation follows the official protocol of RoboDojo without modification.
The benchmark has 42 base tasks and 12 randomized variants of the generalization tasks, which gives 54 task configurations.
Each configuration is run for the number of trials set by the benchmark, 25 or 50, which gives 2,100 trials for one seed.
We repeat the evaluation with seeds 0, 1, and 2, for 6,300 trials in total, and report the average.
The simulator uses the dual-arm ARX X5 robot, and the policy receives the head camera and the two wrist cameras.

\begin{table*}[t]
  \centering
  \caption{\textbf{RoboDojo results.} Success rate (SR) in percent and score for each category. The results of the other methods are those reported by InternW0-$\Delta$~\cite{miao2026internw0delta}.}
  \label{tab:suppl:robodojo}
  \footnotesize
  \setlength{\tabcolsep}{3pt}
  \begin{tabular*}{\linewidth}{@{\extracolsep{\fill}}lcccccccccccccc@{}}
    \toprule
    & \multicolumn{2}{c}{Gen-Base} & \multicolumn{2}{c}{Gen-Rand} & \multicolumn{2}{c}{Precision} & \multicolumn{2}{c}{Long-Horizon} & \multicolumn{2}{c}{Memory} & \multicolumn{2}{c}{Open} & \multicolumn{2}{c}{Overall} \\
    Method & SR & Score & SR & Score & SR & Score & SR & Score & SR & Score & SR & Score & SR & Score \\
    \midrule
    \multicolumn{15}{@{}l}{\emph{VLA}} \\
    X-VLA~\cite{zheng2025xvla} & 12.00 & 17.90 & 1.00 & 3.04 & 12.00 & 18.32 & 9.75 & 16.53 & 3.56 & 4.76 & 0.50 & 0.55 & 6.52 & 10.13 \\
    $\pi_{0.5}$~\cite{black2025pi05} & 15.00 & 20.93 & 1.00 & 5.82 & 5.50 & 12.40 & 14.67 & 23.54 & 4.56 & 5.78 & 1.67 & 1.98 & 6.91 & 11.41 \\
    Spatial Forcing~\cite{li2025spatialforcing} & 15.00 & 21.25 & 4.00 & 6.98 & 10.58 & 17.33 & 14.58 & 23.26 & 4.11 & 5.43 & 1.58 & 1.78 & 8.04 & 12.38 \\
    Xiaomi-Robotics-1~\cite{xiaomi2026robotics1} & 28.00 & 35.65 & 6.00 & 11.44 & 18.83 & 26.69 & 23.67 & 38.39 & 6.56 & 7.81 & 3.58 & 3.94 & 13.93 & 20.07 \\
    \midrule
    \multicolumn{15}{@{}l}{\emph{WAM}} \\
    Fast-WAM~\cite{yuan2026fastwam} & 2.00 & 4.33 & 0.00 & 0.34 & 0.00 & 1.96 & 5.17 & 9.14 & 3.44 & 3.55 & 0.42 & 0.42 & 2.03 & 3.48 \\
    OpenWAM-$\alpha$~\cite{openwam2026} & 25.56 & 33.16 & 4.11 & 8.26 & 9.25 & 18.45 & 25.33 & 34.93 & 9.11 & 10.41 & 1.08 & 1.41 & 11.92 & 17.18 \\
    InternW0-$\Delta$~\cite{miao2026internw0delta} & 33.78 & 40.98 & 11.78 & 19.19 & 23.25 & 31.98 & 29.33 & 46.29 & 34.00 & 34.67 & 10.17 & 10.84 & 23.91 & 30.77 \\
    \midrule
    Ours, egocentric only & 13.33 & 20.53 & 1.67 & 5.48 & 7.25 & 13.99 & 15.92 & 26.60 & 4.89 & 6.36 & 0.67 & 0.91 & 7.38 & 12.53 \\
    \bottomrule
  \end{tabular*}
\end{table*}

\subsection{LIBERO-PRO}
We also evaluate the egocentric run on LIBERO-PRO~\cite{zhou2025liberopro}, which perturbs the objects, the initial positions, the instructions, and the tasks of the four LIBERO suites.
The model is the one evaluated on LIBERO-Plus in Sec.~5, pretrained on egocentric data for 90k steps and post-trained on the LIBERO demonstrations with the settings of \cref{tab:suppl_posttrain}, and it is not trained further for this benchmark.
Each of the four perturbations is applied to the 10 tasks of every suite with 50 episodes per task, which gives 2,000 episodes per perturbation and 8,000 in total, and the environment perturbation is not evaluated because its files are not released.
\Cref{tab:suppl:liberopro} compares the result with the official leaderboard, from which we average the four suites and omit the environment perturbation.
On the unperturbed tasks our model reaches 98.1\%.
Its total over the four perturbations is 51.6\%, between $\pi_0$ and $\pi_{0.5}$.
It is lower than the three vision-language-action models under object perturbation and far higher under task perturbation, where these models are close to zero.
The table also lists three world action models with the results reported by PrismWAM~\cite{xin2026prismwam}.
Our model is above 4D-WAM and Fast-WAM, the latter of which uses no embodied pretraining, and below OpenWAM-$\alpha$, which is pretrained on robot and human data.

\begin{table}[t]
  \centering
  \caption{\textbf{LIBERO-PRO results.} Success rate in percent under object, position, semantic, and task perturbation, averaged over the four LIBERO suites. The results of the vision-language-action models are from the official leaderboard, and rows marked with $\dagger$ are reported by PrismWAM~\cite{xin2026prismwam}. The total is the mean of the four columns.}
  \label{tab:suppl:liberopro}
  \small
  \setlength{\tabcolsep}{4pt}
  \resizebox{\linewidth}{!}{\begin{tabular}{@{}lccccc@{}}
    \toprule
    Method & Object & Position & Semantic & Task & Total \\
    \midrule
    OpenVLA~\cite{kim2024openvla} & 93.0 & 0.0 & 97.2 & 0.0 & 47.6 \\
    $\pi_0$~\cite{black2024pi0} & 90.5 & 0.0 & 90.5 & 0.0 & 45.2 \\
    $\pi_{0.5}$~\cite{black2025pi05} & 96.0 & 20.8 & 95.8 & 0.8 & 53.3 \\
    \midrule
    Fast-WAM~\cite{yuan2026fastwam}$^\dagger$ & 73.0 & 0.1 & 82.9 & 14.9 & 42.7 \\
    4D-WAM~\cite{yang20264dwam}$^\dagger$ & 80.8 & 3.9 & 95.9 & 21.1 & 50.4 \\
    OpenWAM-$\alpha$~\cite{openwam2026}$^\dagger$ & 84.5 & 26.1 & 96.0 & 25.3 & 57.9 \\
    \midrule
    Ours, egocentric only & 80.3 & 11.2 & 94.4 & 20.6 & 51.6 \\
    \bottomrule
  \end{tabular}}
\end{table}

\section{Discussion}
Our model is not designed to obtain the highest score on a benchmark, and several methods in Tab.~3 of the main text reach higher success with robot data in pretraining.
This work instead asks how egocentric data should be used in pretraining and how much it is worth relative to robot data, and it answers both questions under a protocol in which one design choice changes at a time.
We discuss below how these questions relate to prior work.

\paragraph{Scale and the value of human data.}
HumanScale~\cite{humanscale2026}, Open-HumanWAM~\cite{ma2026openhumanwam}, and Dyna-2~\cite{dyna2026dyna2} study how downstream performance grows with the amount of egocentric data, up to 50k hours and one million hours in the latter two.
Ego4WAM~\cite{sun2026ego4wam} examines the type of supervision, and OpenWAM~\cite{openwam2026} and Tang et al.~\cite{tang2026whatmatterswam} examine the architecture of world action models.
These works ask how much data is needed or which model to use, and their settings differ in the action representation, in the handling of human appearance, and in whether robot data enters pretraining.
Our study is complementary.
We fix the model and the amount of data and vary only how the data is used, so that each of the five conclusions of Sec.~4 can be attributed to one choice.
Sec.~5 then applies the resulting recipe at 17.5k hours and compares it with robot pretraining at the same number of training samples, where egocentric pretraining achieves about 90\% of the improvement of robot pretraining.

\paragraph{Action-free video and latent actions.}
Motus~\cite{bi2025motus}, WALA~\cite{liu2026wala}, ZimaBlue~\cite{wu2026zimablue}, RynnVLA-Latent~\cite{zhao2026rynnvlalatent}, and EgoWAM~\cite{li2026egowam} learn from video without action labels, through latent actions or through prediction outside pixel space.
Such methods matter for egocentric data because most human video has no 3D hand annotation, and in our corpus the two sources without annotations keep only 10.6\% of their raw hours after reconstruction and filtering.
Our study of Q3 covers only the plain case in which the video expert is pretrained on video prediction without any action supervision.
In this case the model stays close to training from scratch, while joint pretraining on the same video improves it, and action-only pretraining in Sec.~F.1 also falls short of joint pretraining.
We read this as evidence that the gain comes from training the two experts together and not from either signal alone.
We believe that, in current imitation learning, learning human actions helps the learning of the policy, so pretraining on video alone is unlikely to exceed joint pretraining in downstream success.
Pretraining on egocentric video, and more broadly on natural video, nevertheless remains a promising path to scale.

\end{document}